\documentclass{article}

\usepackage{microtype}
\usepackage{graphicx}
\usepackage{subcaption}
\usepackage{booktabs}
\usepackage{multirow}
\usepackage{array}
\usepackage{enumitem}
\usepackage{hyperref}

\PassOptionsToPackage{noend}{algorithmic}
\usepackage[preprint]{icml2027}

\usepackage{amsmath}
\usepackage{amssymb}
\usepackage{mathtools}
\usepackage{amsthm}
\usepackage[capitalize,noabbrev]{cleveref}

\renewcommand{\algorithmicrequire}{\textbf{Input:}}
\renewcommand{\algorithmicensure}{\textbf{Output:}}
\renewcommand{\algorithmiccomment}[1]{\hfill$\triangleright$~#1}

\usepackage{multicol}
\usepackage[listings,breakable,skins]{tcolorbox}
\lstdefinestyle{router}{basicstyle=\ttfamily\fontsize{6.2}{7.3}\selectfont, columns=fullflexible, keepspaces=true,
  breaklines=true, breakatwhitespace=true, breakindent=1.5em, showstringspaces=false, upquote=false,
  aboveskip=0pt, belowskip=0pt}
\lstdefinestyle{routercode}{language=Python, basicstyle=\ttfamily\fontsize{5.3}{5.9}\selectfont, columns=fixed,
  basewidth=0.6em, breaklines=true, breakatwhitespace=true, breakindent=1.2em, showstringspaces=false, multicols=2,
  numbers=left, numberstyle=\fontsize{4.3}{5.9}\selectfont\color{black!50}, numbersep=4pt, xleftmargin=12pt,
  aboveskip=0pt, belowskip=0pt, keywordstyle=\color{blue!60!black}, commentstyle=\color{green!40!black},
  stringstyle=\color{red!55!black}}
\tcbset{routerbase/.style={listing only, breakable, enhanced, listing options={style=router},
  boxrule=0.4pt, arc=1pt, left=4pt, right=4pt, top=2pt, bottom=2pt, before skip=4pt, after skip=4pt,
  fonttitle=\footnotesize\bfseries, toptitle=1pt, bottomtitle=1pt, coltitle=black}}
\newtcblisting{routerctx}[1]{routerbase, title={#1}, colback=black!2, colframe=black!35, colbacktitle=black!10}
\newtcblisting{routerdec}[1]{routerbase, title={#1}, colback=blue!2, colframe=blue!35!black!50, colbacktitle=blue!10}

\icmltitlerunning{Bundle Within, Hand Off Across}

\begin{document}

\twocolumn[
  \icmltitle{Bundle Within, Hand Off Across:\\
    Decision Ownership for LLM Kernel Optimization}

  \icmlsetsymbol{equal}{*}

  \begin{icmlauthorlist}
\icmlauthor{Lin Gao}{cmu}
\icmlauthor{Ziqi Liu}{cmu}
\icmlauthor{Zhe Xiao}{cmu}
\end{icmlauthorlist}

\icmlaffiliation{cmu}{Carnegie Mellon University}
\icmlcorrespondingauthor{Lin Gao, Ziqi Liu, Zhe Xiao}{\{lingao, ziqiliu3, zhex\}@andrew.cmu.edu}

  \icmlkeywords{LLM agents, GPU kernel optimization, Triton, tree search}

  \vskip 0.3in
]

\printAffiliationsAndNotice{}

\begin{abstract}
  LLM agents can now write GPU kernels, but each of their optimization steps is judged only by a single measured speedup, and the decisions of the optimization have no clear owners. Free-scope agents mix several changes in one edit, so it is unclear which change helped, and the edit history of every kernel is hard to read. Staged agents follow a preset order and cannot track a bottleneck that moves as the kernel is optimized. We propose decision ownership, which gives each of these decisions a clear owner. We implement this principle in MEAKO, Mixture of Expert Agents for Kernel Optimization. Tuning decisions are divided into optimization directions, and each direction belongs to one expert, which bundles the related changes within its direction into one edit, using its own profile filter, playbook, and private memory. Search decisions belong to an LLM router: at each step it reads the profiles and lineages of the candidate kernels, selects one from the dynamic pool, and hands it off across directions to the experts that address its measured bottleneck. A rule-based progress monitor controls the exploration mode. On KernelBench with an NVIDIA A100 GPU, under an evaluation protocol that closes known loopholes, MEAKO reaches a geometric mean speedup of 3.23$\times$ over PyTorch across all three levels, 1.28$\times$ to 1.54$\times$ that of existing agent frameworks, and it also leads them at equal cost.
\end{abstract}

\section{Introduction}
\label{sec:intro}

\begin{figure}[t]
\centering
\includegraphics[width=\columnwidth]{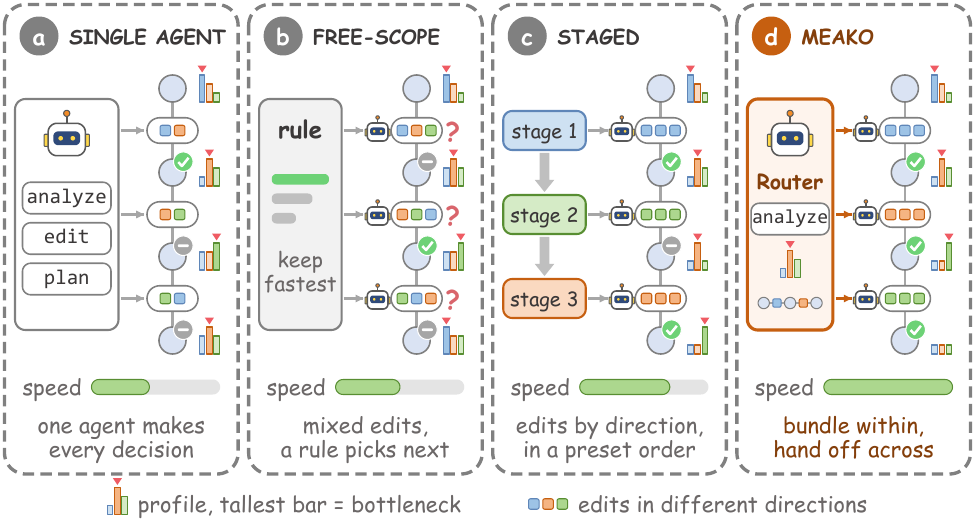}
\caption{Kernel optimization across four agent frameworks. (a) A single agent makes every decision. (b) Free-scope agents mix several directions in one edit, and a rule keeps the fastest kernel. (c) Staged agents follow a preset order of directions. (d) MEAKO reads the profile and the lineage and hands off to the matching expert.}
\label{fig:teaser}
\end{figure}

LLM agents now write GPU kernels for deep learning operators that often run faster than PyTorch eager mode \citep{KernelBench,STARK,EGG,AutoKernel,KernelBand}. Most of them follow a keep-or-discard loop, in which a single measured speedup decides whether an edit survives. Such a loop involves three kinds of decisions: tuning decisions, that is, how the code is changed; search decisions, that is, which kernel is edited next and in which direction; and the mode that the search follows. Existing agent frameworks give these decisions no clear owner. A single agent in a reason-and-act loop \citep{ReAct} takes on all of them (\cref{fig:teaser}a). In free-scope agents, every code edit is unconstrained and does not separate optimization directions, and the overall direction of the search is implicit in the successive edits or left to a programmed selection rule \citep{AlphaEvolve,STARK}. Staged agents restrict each edit to one optimization direction, but the order of the directions is preset \citep{EGG,XeForge}.

All these designs leave performance behind. A single agent packs the three kinds of decisions into one context, and the reasoning of LLMs degrades as their input grows \citep{SameTaskMoreTokens}. It can neither specialize nor keep a high-level view of the search. A free-scope edit often mixes several kinds of change \citep{EvoTrace}, which in a kernel target different bottlenecks or metrics. One speedup cannot tell them apart, and the edit history of the kernel becomes hard to read. In \cref{fig:teaser}b, every edit mixes changes of several directions. A useful change can be cancelled by another change in the same edit, the edit gains nothing, and the useful change is discarded with it. We call this failure \textbf{burial}, and its converse, in which a harmful change survives alongside a useful one, is known as \textbf{hitchhiking} \citep{MitchellForrestHolland}. A staged agent avoids mixing but cannot follow the bottleneck. In \cref{fig:teaser}c, the bottleneck moves to another direction after the first stage, but the preset order turns to a different direction next. When that direction later becomes the bottleneck, its stage has already passed. The bottleneck that limits a kernel can move after any edit, and neither a preset order nor a rule that ranks kernels by speed alone can see it.

We propose \textbf{decision ownership}, which gives every kind of decision a dedicated owner. Tuning decisions are divided into \textbf{optimization directions}, such as parallel mapping, tiling, and reduction, and each direction belongs to one expert. An expert bundles the related changes within its direction into one edit and leaves the decisions of other directions to their own experts. Every edit thus comes from one direction, and the lineage of a kernel reads as a sequence of edits, each named by its expert. Search decisions belong to an LLM router. It reads the profiles and lineages of the candidate kernels, combines the short-term view with the long-term trend of the search, selects one kernel, and hands it off to the experts whose direction matches its bottleneck (\cref{fig:teaser}d). The order of the optimization thus follows the bottleneck rather than preset stages. Which mode the search follows, whether it continues, falls back, or stops, is decided by a rule-based progress monitor. In short, we \textbf{bundle within directions and hand off across directions}.

We implement this principle in MEAKO, a Mixture of Expert Agents for Kernel Optimization. Each of its direction experts is a plug-and-play module with its own profile filter, playbook, and private memory, so it specializes in its direction, and the pool can grow or shrink with new hardware features and methods. The framework fixes neither the number nor the content of the directions, and we instantiate it with nine direction experts. Bundling within directions and handing off across directions support each other: edits of a single direction make the search record readable for the router, and the handoffs of the router let an optimization that spans several directions be completed step by step.

This paper makes three contributions.
\begin{itemize}
\item \textbf{Decision ownership.} We trace the limits of existing LLM agents for kernel optimization to decisions that have no clear owner, and we propose decision ownership, which gives every kind of decision a dedicated owner.
\item \textbf{The MEAKO framework.} MEAKO implements this principle. Direction experts make the tuning decisions and \textbf{bundle within} directions, an LLM router makes the search decisions and \textbf{hands off across} directions, and a rule-based progress monitor controls the exploration mode from the search state.
\item \textbf{Results.} On KernelBench, under an evaluation protocol that closes known loopholes, MEAKO reaches 3.06$\times$, 3.73$\times$, and 2.68$\times$ over PyTorch eager on Levels 1, 2, and 3, the highest speedup at every level among compiler, one-shot, and agentic baselines including DeepSeek Harness, STARK, and EGG. At equal cost, it is ahead of the agentic baselines at every budget above 2.3 USD per task.
\end{itemize}

\begin{figure*}[t]
\centering
\includegraphics[width=\textwidth]{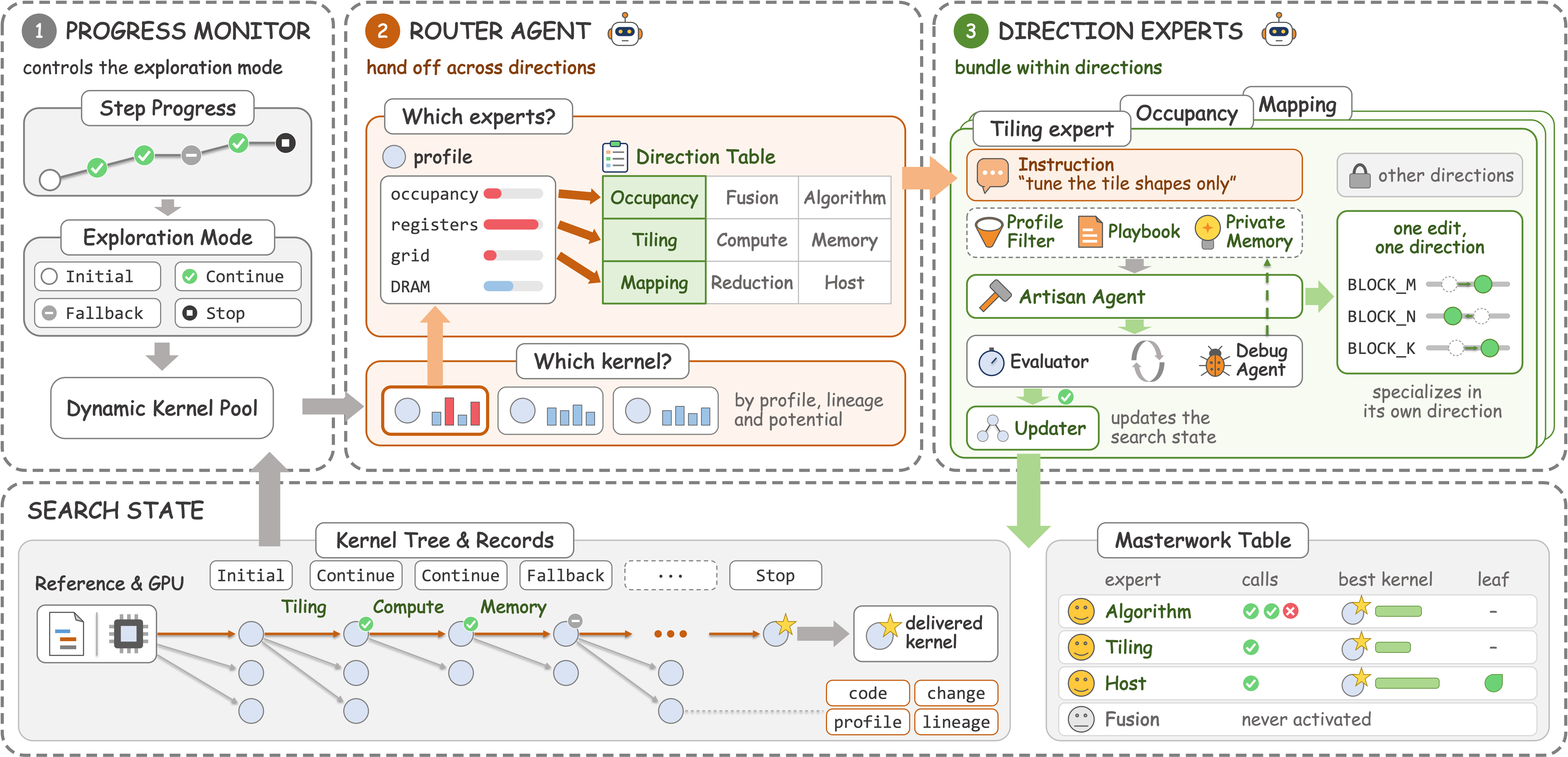}
\caption{Overview of MEAKO. Top: the three owners of one step. (1) The progress monitor sets the exploration mode, which determines the dynamic kernel pool. (2) The router agent selects one kernel from the pool and dispatches the experts that specialize in its bottlenecks, as listed in the direction table. (3) Each direction expert edits the kernel within its own direction, using its profile filter, playbook, and private memory. Bottom: the search state, the kernel tree with its records and the Masterwork table.}
\label{fig:framework}
\end{figure*}

\section{Related Work}
\label{sec:related}

\textbf{LLM agents for kernel optimization.} Kernel agents differ in what one edit may change and in who chooses the next kernel. A single agent revising its own kernel \citep{ReAct,KernelBench} leaves both choices implicit. Free-scope agents such as STARK \citep{STARK}, Astra \citep{Astra}, and KernelEvolve \citep{KernelEvolve} let the LLM decide freely what an edit changes, and KernelBand \citep{KernelBand}, KernelClaw \citep{KernelSkill}, KernelOPT \citep{KernelOPT}, KernelArc \citep{KernelArc}, and QiMeng-Kernel \citep{QiMengKernel} name a category but leave the scope to the LLM. CUDAMaster \citep{CUDAMaster} and MaxKernel \citep{MaxKernel} split the work among agent roles rather than by direction. Staged agents such as EGG \citep{EGG} and Xe-Forge \citep{XeForge} restrict each edit to one optimization direction, but they visit the directions in a preset order, for example with a fixed stage for memory access. STARK, Kernel Forge \citep{KernelForge}, KernelPro \citep{KernelPro}, KernelEvolve, CUDAMaster, and MaxKernel choose the next kernel by a programmed rule, and K-Search \citep{KSearch} uses an LLM world model whose free-form intents leave the tuning decisions without an owner. MEAKO instead gives every kind of decision a dedicated owner.

\textbf{Edit granularity in program search.} Evolutionary coding agents such as AlphaEvolve \citep{AlphaEvolve} mostly make edits that mix several kinds of change \citep{EvoTrace}, which invites hitchhiking \citep{MitchellForrestHolland}. AIDE \citep{AIDE} and AEGIS \citep{RAS} limit each step to one atomic edit, a unit set by size rather than by decisions, and AlphaMemo \citep{AlphaMemo} assigns credit only after the rewrites are entangled. MEAKO sets the unit of an edit by direction instead. Each edit bundles the related changes of one direction, so it is named by that direction and the edit history of the kernel stays readable. Edits of different directions are composed by handoffs.

\textbf{Schedule search and phase ordering.} Choosing the next direction is a phase ordering problem, a classic question in compilers. Halide \citep{Halide}, TVM \mbox{\citep{TVM}}, Ansor \citep{Ansor}, MetaSchedule \citep{MetaSchedule}, and the Triton autotuner \citep{Triton} search predefined spaces of schedules and parameters, so they miss rewrites outside the space, such as turning a direct convolution into an implicit GEMM. Phase ordering methods choose pass sequences by search \citep{Cooper}, reinforcement learning \citep{AutoPhase,CompilerGym}, or the enabling relations between passes \citep{WhitfieldSoffa}, but only over transformations with known semantics. EGG fixes the order of its stages, and KernelBand scores each strategy by its immediate speedup. The router of MEAKO instead hands off across directions by reading the lineage, the profile, and the edit summaries, so the order follows the measured bottleneck.

\section{Method}
\label{sec:method}

\subsection{Overview}
\label{sec:overview}

Given a reference implementation $R$ of an operator with fixed input shapes and a target GPU, an evaluator (\cref{sec:setup}) checks a candidate kernel $k$ for correctness, written $\mathrm{corr}(k)=1$, times it, and returns a profile from Nsight Compute \citep[NCU;][]{NsightCompute}. We seek $k^{\star}=\arg\max_{k:\,\mathrm{corr}(k)=1}s_k$, where $s_k=\lambda(R)/\lambda(k)$ is the speedup over $R$ and $\lambda$ denotes latency.

MEAKO searches a kernel tree with direction experts (\cref{fig:framework}). In each step, a progress monitor emits a signal that sets a kernel pool, and an LLM router picks one kernel from the pool and dispatches up to $K$ experts on it, whose kernels join the tree. Each expert makes the optimization decisions of the direction it specializes in and \textbf{bundles within} it (\cref{sec:experts}), the router makes the search decisions and \textbf{hands off across directions} as the bottleneck of the kernel changes, and the monitor controls the exploration mode of the search (\cref{sec:assignment}). \Cref{alg:search} gives the full search, where $e(k,\iota)$ is the kernel that expert $e$ delivers from $k$ under instruction $\iota$.

\subsection{Direction Experts}
\label{sec:experts}

\textbf{Direction Definition.} An optimization direction is a set of decisions about a kernel that are made together, such as its tile shapes. Each expert $e\in\mathcal{E}$ owns one direction, written as a decision set $\mathcal{O}_e$. The decisions of one direction usually address the same bottleneck of the kernel. Directions interact, as a tile shape also changes register use and occupancy, so the record of an edit names the direction that made it rather than the sole cause of its gain, and the interactions are left to later handoffs. We divide the optimization of a kernel by direction and assign each direction to its expert, and a set of directions is valid if every direction has profile signals by which the router can recognize it as the bottleneck.

\textbf{Expert composition.} Each expert consists of a profile filter, a playbook, an artisan agent, a debug agent, an updater, and a private memory (\cref{fig:framework}, right). The profile filter distills the raw profile of the input kernel into the metrics that matter for the direction, such as occupancy and register counts for tiling. The playbook is a fixed document of the direction that helps the expert master it. The artisan agent receives the selected kernel, its speedup, the filtered profile, the router's instruction, the playbook, and the memory, and returns a complete kernel with a short edit summary. If the kernel fails to compile, violates the measurement protocol, disagrees with the reference, crashes, or times out, the debug agent diagnoses the error and writes a repair plan, and the artisan agent repairs the kernel according to the plan, for a bounded number of rounds. The debug agent only diagnoses, and the artisan agent is instructed to leave the decisions of other directions unchanged. When a kernel passes, the updater writes it and its record into the search state. Experts cannot see one another, and only the router holds the direction table.

\textbf{Specialization.} MEAKO uses three mechanisms to keep each expert specialized in its direction. (1)~The evaluator returns rich run-time information about a kernel, and the profile filter of each expert turns it into the metrics that its own direction analyzes. (2)~Each artisan agent has its own playbook, which gives the diagnostic signals, the optimization methods, examples of good code transformations, and the common correctness pitfalls of its direction. (3)~Each expert has a private memory of four parts, which differ in who writes them and when (Appendix~\ref{app:internals}). The \emph{mistake experience} is written asynchronously by the debug agent after every round (every dispatch of the expert) and holds lessons distilled from what was tried and what went wrong. The other three parts are written by the program. The \emph{last output} is written after a successful delivery and is the kernel the expert delivered most recently, a successful precedent for its next call. The \emph{lineage notes} are looked up from the lineage of the input kernel when the expert receives it, and list its own edits already in that lineage, which gives it a global view. The \emph{last input} is written before every run of the artisan agent and is the input of its previous run in the same round, so that the expert does not retry a failed change within a round. Through its private memory, each expert accumulates experience of its own as it is called again. The memory is not kept across tasks.

\begin{algorithm}[t]
\caption{The MEAKO search, one step per iteration.}
\label{alg:search}
\begin{algorithmic}[1]
\REQUIRE reference $R$, experts $\mathcal{E}$, router $\rho$
\ENSURE kernel $k^{\star}$
\STATE $\mathcal{T}\gets\{k_{\mathrm{ref}}\}$,\quad $\mathcal{M}\gets\varnothing$,\quad $t\gets 0$
\WHILE{the signal $\sigma_t$ of the monitor is not \textsc{Stop}}
\STATE $P_t\gets$ kernel pool for $\sigma_t$ \COMMENT{\eqref{eq:pool}}
\IF{$\sigma_t=\textsc{Initial}$}
\STATE $\iota_1,\dots,\iota_n\gets$ designs proposed by $\rho$
\STATE $\mathcal{S}\gets$ correct kernels among $E_0(k_{\mathrm{ref}},\iota_i)$, $i\le n$
\STATE $\mathcal{S}^{+}\gets$ correct kernels among $e_{\mathrm{rw}}(k,\iota_{\mathrm{rw}})$, $k\in\mathcal{S}$
\STATE $C_t\gets\mathcal{S}\cup\mathcal{S}^{+}$
\ELSE
\STATE $\mathcal{R}_t\gets\bigl(\{r(c)\}_{c\in P_t},\ \mathrm{res}_{t-1},\ \mathrm{top}(\mathcal{T}),\ \mathcal{M},\ \mathcal{O}\bigr)$
\STATE $\bigl(k_t,A_t,\{\iota_e\}\bigr)\gets\rho(\sigma_t,P_t,\mathcal{R}_t)$ \COMMENT{\eqref{eq:step}}
\STATE $C_t\gets$ correct kernels among $e(k_t,\iota_e)$, $e\in A_t$
\ENDIF
\STATE called experts update their private memories
\STATE add $C_t$ to the kernel tree $\mathcal{T}$ with their records
\STATE update the Masterwork table $\mathcal{M}$,\ \ $t\gets t+1$
\ENDWHILE
\STATE re-measure the $N$ fastest kernels of $\mathcal{T}$
\STATE \textbf{return} the fastest kernel in the re-measurement
\end{algorithmic}
\end{algorithm}

\subsection{Expert Assignment}
\label{sec:assignment}

\textbf{Search state.} The search state of MEAKO has two parts, the kernel tree with its records and the Masterwork table. The first records the search in the order of its steps and the second by direction, and both are updated as the components run.

\textbf{Kernel tree and records.} All correct kernels form a tree $\mathcal{T}$ rooted at the reference $k_{\mathrm{ref}}$ with $s_{k_{\mathrm{ref}}}=1$. Every delivered kernel is a child of the kernel it started from, and regressions are kept. Each node stores a record of its kernel $c$,
\begin{equation}
r(c)=\bigl(\mathrm{code}(c),\ \mathrm{chg}(c),\ \mathrm{prof}(c),\ \mathrm{lin}(c)\bigr),
\label{eq:record}
\end{equation}
namely the kernel code, the change, the profile, and the lineage. The change names the expert $e(c)$ that produced $c$ from its parent $p(c)$, with an edit summary and the relative speedup $s_c/s_{p(c)}$. The profile holds $s_c$ and the profiler metrics that show the bottleneck. The lineage is the sequence of changes from $k_{\mathrm{ref}}$ to $c$, each of which is a code edit.

\textbf{Masterwork table.} The Masterwork table $\mathcal{M}$ summarizes the tree by expert. For each expert $e\in\mathcal{E}$, it keeps $(k_e^{*}, s_e^{*}, \ell_e, c_e, m_e)$, which are the best kernel the expert has delivered, its speedup, whether this kernel is still a leaf of $\mathcal{T}$, the number of calls, and the number of successful calls. An expert without calls is marked as never activated. Let $\mathrm{imp}_\varepsilon(c\mid p)$ denote $s_c>(1+\varepsilon)\,s_p$, with $\varepsilon$ set slightly above the measurement noise. A delivered kernel $k'$ replaces $k_e^{*}$ if the entry is empty or $\mathrm{imp}_\varepsilon(k'\mid k_e^{*})$ holds. We write $\mathcal{B}^{*}$ for the best kernels in the table, which are the best kernels the experts have delivered so far. Keyed by expert, the table records the best result of each expert. It thereby prevents burial, since even when later steps in a wrong direction make the descendants of an intermediate kernel slower, the table still holds that kernel as the best of its expert.

\textbf{Progress monitor.} Before every step $t$, the rule-based progress monitor reads the tree and the Masterwork table and emits a signal $\sigma_t$. Let $k_{t-1}$ denote the kernel selected in the previous step and $C_{t-1}$ the correct kernels delivered in it.\looseness=-1
\begin{itemize}[leftmargin=*,topsep=2pt,itemsep=1pt,parsep=0pt,partopsep=0pt]
\item \textsc{Initial} is emitted at $t=0$, when the tree holds only the reference.
\item \textsc{Continue} is emitted when the previous step paid off, that is, when $\mathrm{imp}_\varepsilon(c\mid k_{t-1})$ holds for some $c\in C_{t-1}$.
\item \textsc{Fallback} is emitted when no kernel of the previous step improves by more than $\varepsilon$ or every expert failed. The branch then counts as saturated or as a failed attempt.
\item \textsc{Stop} ends the search and is emitted when $T$ steps after the initial one have run, when the best speedup has not risen by more than $\varepsilon$ for $\pi$ steps, or when a memory-bound kernel already runs close to the bandwidth limit \citep{SOLExecBench} (Appendix~\ref{app:stopping}).
\end{itemize}
On \textsc{Stop}, the $N$ fastest kernels are re-measured, since a maximum over noisy measurements is optimistic, and the fastest of them is delivered.

\begin{figure}[t]
\centering
\includegraphics[width=\columnwidth]{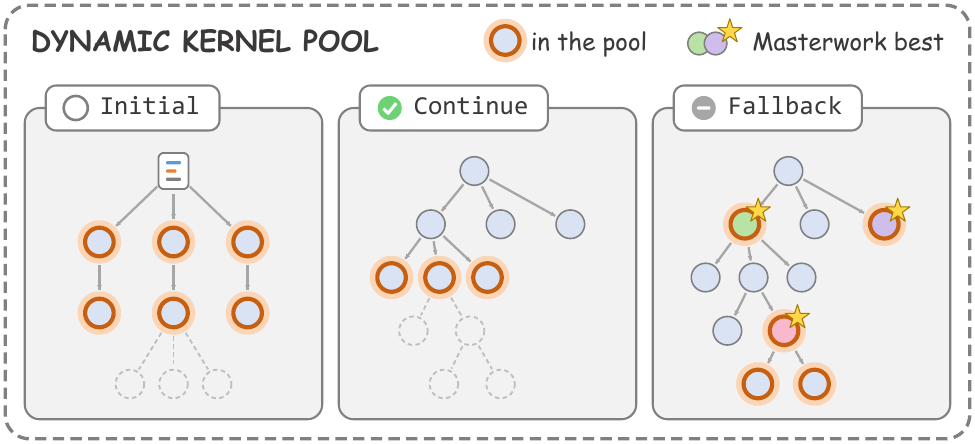}
\caption{The dynamic kernel pool under the three signals. \mbox{\textsc{Initial}}: after the initial step, the pool holds the seeds and their rewrites. \textsc{Continue}: the pool holds the kernels of the last step. \textsc{Fallback}: the pool adds the best kernel of each expert from the Masterwork table, which may be an inner node or a leaf.}
\label{fig:directions}
\end{figure}

\textbf{Dynamic kernel pool.} The signal determines the kernel pool $P_t\subseteq\mathcal{T}$ from which the router starts step $t$ (\cref{fig:directions}),
\begin{equation}
P_t=\begin{cases}
\{k_{\mathrm{ref}}\}, & \sigma_t=\textsc{Initial},\\[2pt]
C_{t-1}, & \sigma_t=\textsc{Continue},\\[2pt]
C_{t-1}\cup\mathcal{B}^{*}, & \sigma_t=\textsc{Fallback}.
\end{cases}
\label{eq:pool}
\end{equation}
Under \textsc{Continue} the pool holds all kernels of the previous step rather than only the fastest, so the router may prefer a slower kernel with more headroom or a clearer bottleneck. Under \textsc{Fallback} it adds $\mathcal{B}^{*}$ from the Masterwork table, so the search can restart from another promising direction. Either way $C_{t-1}\subseteq P_t$, so every kernel is eligible in the step after its delivery, whatever its speed.

\textbf{Router decisions.} The router $\rho$ is an LLM. Its context $\mathcal{R}_t=(\{r(c)\}_{c\in P_t},\mathrm{res}_{t-1},\mathrm{top}(\mathcal{T}),\mathcal{M},\mathcal{O})$ holds the full record $r(c)$ of every kernel in the pool, the result $\mathrm{res}_{t-1}$ of the previous step ($k_{t-1}$ and, for each dispatched expert, its instruction, whether it delivered a correct kernel, and the speedup of that kernel), the topology $\mathrm{top}(\mathcal{T})$ of the kernel tree, the Masterwork table $\mathcal{M}$, and the direction table $\mathcal{O}$, which lists the direction each expert specializes in and the profile signals of that direction (Appendix~\ref{app:router}). Under \textsc{Initial} it proposes $n$ structurally different designs in one call, the seed expert $E_0\in\mathcal{E}$ implements each as a complete kernel, called a seed, and each correct seed is passed once to a designated rewrite expert $e_{\mathrm{rw}}\in\mathcal{E}$ with a fixed rewrite instruction $\iota_{\mathrm{rw}}$ (Appendix~\ref{app:initial}). The seeds and their rewrites form $C_0$. In every later step the router returns
\begin{equation}
\begin{gathered}
\bigl(k_t,\ A_t,\ \{\iota_e\}_{e\in A_t}\bigr)=\rho(\sigma_t,P_t,\mathcal{R}_t),\\
k_t\in P_t,\qquad A_t\subseteq\mathcal{E},\qquad 1\le|A_t|\le K,
\end{gathered}
\label{eq:step}
\end{equation}
that is, a kernel, a set of experts, and an instruction for each. To decide, the router weighs the global state of the search, the code of the kernels, their bottlenecks, the optimization directions, and the track record of the experts. It then selects one kernel from the pool and dispatches it to at most $K$ different experts. Dispatching several experts in one step gives a kernel with more than one bottleneck several attempts at once. The router may also choose to spend a dispatch on an expert that has never been called. We call a dispatch a \textbf{handoff} when its expert differs from the expert that delivered $k_t$. The router alone decides a handoff, since experts cannot see one another.

\textbf{Decision ownership.} This design gives every decision of the optimization a clear owner. The router steers the overall course of the optimization and revises its decisions as the search state is updated, without attending to any code edit. Each expert has only a local view and makes no global decisions. It tunes the kernel as far as it can within its own direction. As the search proceeds, its experience in that direction becomes more specific to the task. The monitor adjusts the exploration mode as the search state changes, and its dynamic kernel pool keeps the router's context from being flooded with unhelpful kernel code, which gives the router a clear decision boundary. The search state maintains the whole optimization at run time and thereby gives the LLMs in MEAKO a context that is \mbox{updated dynamically.}\looseness=1

\section{Experiments}
\label{sec:experiments}

We organize the experiments around five questions.
\begin{itemize}[leftmargin=*,topsep=2pt,itemsep=1pt,parsep=0pt,partopsep=0pt]
  \item \textbf{RQ1} Does MEAKO produce faster kernels than existing agent frameworks on KernelBench?
  \item \textbf{RQ2} How much does each component contribute, the router, the direction experts, and the progress monitor?
  \item \textbf{RQ3} How does MEAKO optimize a single kernel, step by step?
  \item \textbf{RQ4} Does MEAKO still gain on a complete decode step that a serving engine already accelerates?
  \item \textbf{RQ5} How do the experts, the router, and the monitor operate across many runs?
\end{itemize}

\begin{table}[t]
\centering
\caption{The seed expert and the nine direction experts of our experiments, with the focus of each. Appendix~\ref{app:experts} gives their methods.}
\label{tab:experts}
\footnotesize
\setlength{\tabcolsep}{5pt}
\renewcommand{\arraystretch}{0.92}
\begin{tabular}{@{}ll@{}}
\toprule
Expert & Focus \\
\midrule
E0 Seed & writes the starting kernels \\
E1 Operator fusion & Which kernels exist \\
E2 Algorithm reformulation & Mathematical form \\
E3 Parallel mapping & Grid mapping, split-K \\
E4 Tiling & \texttt{BLOCK\_*} tile shapes \\
E5 Memory access & How memory is accessed \\
E6 Latency hiding \& occupancy & Stages, warps, registers \\
E7 Compute efficiency & Arithmetic and indexing cost \\
E8 Reduction \& scan & Reductions, scans, pooling \\
E9 Host \& launch overhead & Host-side wrapper code \\
\bottomrule
\end{tabular}
\end{table}

\begin{table*}[t]
  \centering
  \caption{Main results on KernelBench. We report Success, Fast$_1$, and the geometric mean speedup over PyTorch eager on the three levels.}
  \label{tab:main}
  \small
  \setlength{\tabcolsep}{4.5pt}
  \begin{tabular}{l ccc ccc ccc}
    \toprule
    \multirow{2}{*}{Method}
      & \multicolumn{3}{c}{Level 1}
      & \multicolumn{3}{c}{Level 2}
      & \multicolumn{3}{c}{Level 3} \\
    \cmidrule(lr){2-4} \cmidrule(lr){5-7} \cmidrule(lr){8-10}
      & Success & Fast$_1$ & Speedup
      & Success & Fast$_1$ & Speedup
      & Success & Fast$_1$ & Speedup \\
    \midrule
    torch.compile
      & 100\% & 60\% & 1.45$\times$
      & 100\% & \textbf{100\%} & 1.57$\times$
      & 100\% & 90\% & 1.71$\times$ \\
    torch.compile, max-autotune
      & 100\% & 60\% & 1.48$\times$
      & 100\% & \textbf{100\%} & 1.63$\times$
      & 100\% & 90\% & 1.72$\times$ \\
    \midrule
    One-shot, DeepSeek V4 Pro
      & 87\% & 58\% & 1.40$\times$
      & 55\% & 35\% & 1.64$\times$
      & 65\% & 25\% & 0.78$\times$ \\
    One-shot, GPT-5.4
      & 85\% & 38\% & 1.25$\times$
      & 82\% & 35\% & 1.04$\times$
      & 75\% & 20\% & 0.75$\times$ \\
    \midrule
    DeepSeek Harness
      & 97\% & 75\% & 1.81$\times$
      & 100\% & 85\% & 2.72$\times$
      & 100\% & 75\% & 2.30$\times$ \\
    EGG
      & 100\% & 78\% & 1.89$\times$
      & 100\% & 72\% & 2.49$\times$
      & 100\% & 65\% & 1.80$\times$ \\
    STARK
      & 100\% & 87\% & 2.73$\times$
      & 100\% & 85\% & 2.87$\times$
      & 100\% & 80\% & 1.65$\times$ \\
    \midrule
    MEAKO
      & \textbf{100\%} & \textbf{92\%} & \textbf{3.06$\times$}
      & \textbf{100\%} & 98\% & \textbf{3.73$\times$}
      & \textbf{100\%} & \textbf{95\%} & \textbf{2.68$\times$} \\
    \bottomrule
  \end{tabular}
\end{table*}

\subsection{Experimental Setup}
\label{sec:setup}

\textbf{Benchmark and metrics.} We use 100 representative tasks from all three levels of KernelBench \citep{KernelBench} (Appendix~\ref{app:protocol}), where each task asks for a Triton implementation of a PyTorch module. Following \citet{EGG}, we report Success, the share of tasks with a correct kernel, Fast$_1$, the share with a correct kernel faster than PyTorch eager, and Speedup, the geometric mean speedup over PyTorch eager.

\textbf{Evaluation protocol.} For all methods we close the loopholes through which KernelBench admits speedups that do not come from a faster kernel \citep{TritonRL,CudaForge,Kevin,DrKernel,KernelBenchVerified}. Outputs must match an exact fp32 reference within $10^{-2}$ on the standard inputs and on four hidden transformations of them, with TF32 enabled for the candidate and the baseline alike. The Triton kernels of the candidate must take at least half of the GPU time, a static check rejects exception handling, extra streams, timing changes, and cached results, and tasks whose correctness check cannot fail are excluded. Speedup is the median ratio over paired runs against PyTorch eager on one A100 40GB GPU with L2 flushed, and the best candidates are re-benchmarked before delivery. Appendix~\ref{app:protocol} gives the full protocol, and an LLM judge audits whether the delivered kernels are \mbox{genuine (Appendix~\ref{app:judge}).}\looseness=2

\textbf{Expert pool.} We instantiate MEAKO for Triton kernels with nine direction experts (\cref{tab:experts}), each focusing on one aspect of a Triton kernel and its wrapper, and dispatch at most three experts per step (Appendix~\ref{app:hyper} lists the hyperparameters).

\textbf{Baselines.} We compare with torch.compile in default and max-autotune modes, one-shot generation by DeepSeek V4 Pro and GPT-5.4, the general-purpose single-agent coding framework DeepSeek Harness \citep{DeepSeekHarness}, the free-scope framework STARK \mbox{\citep{STARK}}, and the staged framework EGG \citep{EGG}, which represent the three kinds of existing agent frameworks in \cref{fig:teaser}. Every agentic method uses GPT-5.4 at medium reasoning effort, with details in Appendices~\ref{app:hyper} and~\ref{app:baselines}.\looseness=1

\subsection{Main Results}
\label{sec:main}

\textbf{MEAKO delivers the fastest kernels at every level.} As \cref{tab:main} shows, MEAKO reaches 3.06$\times$, 3.73$\times$, and 2.68$\times$ over PyTorch eager on Levels 1, 2, and 3, which is 1.62$\times$, 1.50$\times$, and 1.49$\times$ the speedup of EGG. It also raises Fast$_1$ over EGG by 14, 26, and 30 points, so the gain comes from accelerating more tasks and not only from a few large wins. Compared with the single agent DeepSeek Harness, MEAKO leads at every level, with 1.69$\times$, 1.37$\times$, and 1.17$\times$ its speedup. Against STARK, the strongest baseline on Levels 1 and 2, the margin is 1.12$\times$, 1.30$\times$, and 1.62$\times$, so it grows as the tasks become more complex. Over all 100 tasks, the geometric mean speedup of MEAKO is 3.23$\times$, which is 1.28$\times$, 1.44$\times$, and 1.54$\times$ that of STARK, DeepSeek Harness, and EGG.

\textbf{The Fast$_1$ gain grows with task complexity.} Level 2 tasks chain several operators and Level 3 tasks are complete networks, so their fast kernels combine fusion with retuned tiling and mapping. On these levels MEAKO accelerates 98\% and 95\% of the tasks, against 72\% and 65\% for EGG, which is where handoffs across directions should matter most, as \cref{sec:ablation} tests.

\begin{figure}[t]
\centering
\includegraphics[width=\columnwidth]{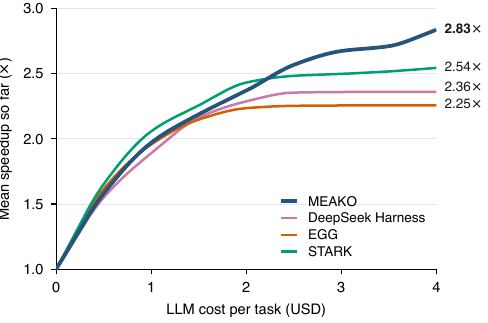}
\caption{Each curve is the best speedup a method has reached within a given cost per task, as a geometric mean over all tasks; a task counts as $1\times$ until the method has a correct kernel faster than PyTorch eager. All methods use the same LLM at the same token rates and run on the same tasks.}
\label{fig:cost}
\end{figure}

\textbf{MEAKO leads at equal cost.} \Cref{fig:cost} compares the agentic methods at equal LLM cost per task. Up to about 1.5 USD, MEAKO, EGG, and the DeepSeek Harness stay within 5\% of one another, and beyond 2.3 USD MEAKO is ahead at every budget. After 2.5 USD the baselines gain at most 3\%, whereas MEAKO gains a further 10\%. Its lead thus comes not from a larger budget but from a search whose order follows the bottleneck of each kernel.

\textbf{The baselines show the value of search and the limits of compilation.} torch.compile never fails and accelerates every Level 2 task, yet its speedups stay between 1.45$\times$ and 1.72$\times$, and max-autotune adds at most 0.06$\times$, since its rewrites are fixed in advance. One-shot generation fails on up to 45\% of the tasks, and even with the LLM that MEAKO uses, it reaches only 1.25$\times$, 1.04$\times$, and 0.75$\times$, so the advantage of the agentic methods comes from measured feedback and search rather than from the model.

\subsection{Ablation Study}
\label{sec:ablation}

\begin{table}[t]
  \centering
  \caption{Ablation on tasks covering all three levels. Each variant removes one component from MEAKO, and Cost and Speedup are given relative to MEAKO.}
  \label{tab:ablation}
  \small
  \setlength{\tabcolsep}{3.5pt}
  \begin{tabular}{@{}l l cc@{}}
    \toprule
    Variant & Removed component & Cost & Speedup \\
    \midrule
    Random assignment & Router & $-8.9\%$ & $-37.1\%$ \\
    Single generalist & Direction experts & $+31.8\%$ & $-21.4\%$ \\
    Greedy search & Monitor and pool & $-5.2\%$ & $-11.5\%$ \\
    Generic playbooks & Playbook knowledge & $-4.9\%$ & $-9.5\%$ \\
    \bottomrule
  \end{tabular}
\end{table}

We remove one component at a time (\cref{tab:ablation}), starting from the same initial step, and each of the three variants targets one kind of decision. For the search decisions, \emph{random assignment} replaces the router by random dispatches of experts on the fastest kernel. For the tuning decisions, \emph{single generalist} merges the nine experts into one that covers every direction, and the number of its calls in each step is sampled from the empirical distribution of the number of experts that MEAKO dispatches per step. For the exploration mode, \emph{greedy search} drops the monitor, so it no longer maintains the search state, and always continues from the fastest kernel. A fourth variant, \emph{generic playbooks}, removes the hand-written knowledge instead: every playbook is cut down to the one-line focus of its direction in \cref{tab:experts}.

\textbf{Every component contributes, the router and the experts most.} Removing the router costs the most, 37.1\% of the speedup, although the experts and their playbooks stay unchanged. An expert helps only when its direction matches the current bottleneck, and only the router, which reads the profile and the lineage of each kernel, can match the two. The single generalist is the only variant that costs more, by 31.8\%, and it is still 21.4\% slower. Its merged playbook lengthens every call, and the reasoning of LLMs degrades as their input grows \citep{SameTaskMoreTokens}, while its edits mix directions, so the router can no longer tell which change helped. Direction experts thus pay off twice, in cost and in speedup. Greedy search loses 11.5\%. Without the monitor and the pool it can only extend its fastest kernel and stalls once that kernel saturates, whereas MEAKO falls back to earlier kernels and other branches. With generic playbooks MEAKO keeps 90.5\% of its speedup at 4.9\% lower cost, so the speedup rests mainly on decision ownership, not on hand-written knowledge.

\begin{figure*}[t]
\centering
\includegraphics[width=\textwidth]{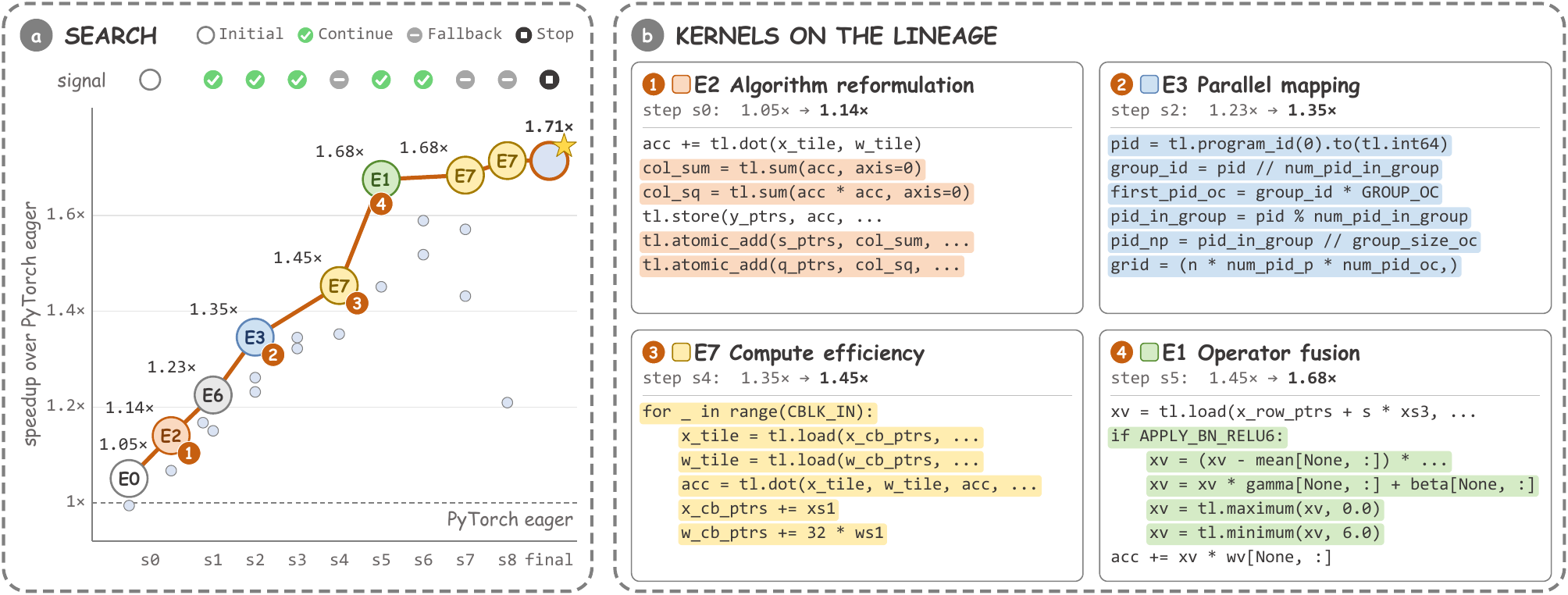}
\caption{Case study on KernelBench Level~3 task~21. (a) The orange line traces the delivered kernel lineage, and gray dots show other valid candidates. The row above shows the signal of every step. (b) Four kernels on the lineage, with the lines each step changed highlighted.}
\label{fig:case}
\end{figure*}

\subsection{Case Study}
\label{sec:case}

\Cref{fig:case} shows one run of MEAKO on Level 3 task 21, an MBConv block that chains a $1\times1$ expansion, a $5\times5$ depthwise convolution, and a $1\times1$ projection, each followed by batch normalization. \textbf{(1) The router matches experts to the current bottleneck.} In the initial profile, the two $1\times1$ convolutions account for about 46\% of the runtime while register pressure limits occupancy, so the router dispatches the tiling, latency hiding, and parallel mapping experts. Later, when separate batch normalization and activation passes account for about 30\% of the kernel time, the router calls the fusion expert. We also replay this run counterfactually: at one step, the experts that the router originally chose are banned and it chooses again (Appendix~\ref{app:replay}). All replays end below the original run, and a ban at any of the first five steps lowers the final speedup by 14\% to 19\%. The choice of the router at each step is thus not interchangeable, later gains build on earlier steps, and the same optimization has a different effect when it is applied at a different time. \textbf{(2) The monitor lets the search return to earlier kernels when progress stalls.} When no candidate of \texttt{s3} exceeds the improvement threshold over its parent, the monitor switches to \textsc{Fallback} at \texttt{s4}, so the router can draw from the best seed and from the best earlier kernel of each expert. The router returns to the kernel delivered at \texttt{s2}, keeps fusion as one direction, and adds the compute efficiency expert \texttt{E7}. The resulting kernel lifts the best speedup from 1.35$\times$ to 1.45$\times$, and the search resumes in \textsc{Continue} mode. \textbf{(3) Experts build on one another's improvements.} In \cref{fig:case}(b), the parallel mapping expert \texttt{E3} first changes how thread blocks are assigned to output positions and channels. Next, the compute efficiency expert \texttt{E7} moves address calculations out of the loop and advances pointers incrementally. Building on this kernel, the fusion expert \texttt{E1} then folds batch normalization and ReLU6 into the convolutions that consume their outputs. This removes two standalone kernel launches and raises the speedup from 1.45$\times$ to 1.68$\times$.

\begin{table}[t]
\centering
\caption{Single-token decode of Qwen3.5-0.8B on an NVIDIA A100 40GB GPU. Latencies are medians of CUDA-graph replays with L2
flushed, in ms, with the speedup over PyTorch eager in parentheses. $B$ is the batch size.}
\label{tab:qwen35-e2e}
\small
\begin{tabular}{rrrr}
\toprule
$B$ & PyTorch eager & vLLM & MEAKO \\
\midrule
1  & 6.329  & 2.286 ($2.77\times$) & \textbf{1.927 ($3.28\times$)} \\
8  & 9.761  & 2.926 ($3.34\times$) & \textbf{2.577 ($3.79\times$)} \\
32 & 21.922 & 4.070 ($5.39\times$) & \textbf{3.951 ($5.55\times$)} \\
\bottomrule
\end{tabular}
\end{table}

\subsection{Practical Application}
\label{app:qwen35-e2e}

The reference on KernelBench is a PyTorch implementation, whereas kernels in practice are written by experts and models run on serving engines that are already much faster. We test MEAKO at both levels. \textbf{At the operator level, MEAKO is faster than expert-written kernels.} On five operators of TritonBench \citep{TritonBench}, it is faster than the established hand-written Triton kernels on an H100, by 1.02$\times$ to 11.30$\times$ (Appendix~\ref{app:tritonbench}), and on two decode operators it beats the library kernels of FLA and vLLM at every batch size we measure (Appendix~\ref{app:deployed}). \textbf{End to end, MEAKO is faster than a serving engine.} On a complete decode step of Qwen3.5-0.8B \citep{Qwen35}, vLLM \citep{vLLM} runs $2.77\times$ to $5.39\times$ faster than PyTorch eager. We let MEAKO optimize this step and compare the delivered implementation with PyTorch eager in Transformers \citep{Transformers} and with vLLM on real-text prompts with 2,048-token prefixes (Appendix~\ref{app:e2e}). As Table~\ref{tab:qwen35-e2e} shows, MEAKO is faster than vLLM at all three batch sizes, by 3\% to 19\%, and reaches $3.28\times$, $3.79\times$, and $5.55\times$ over PyTorch eager.

\subsection{Analysis}
\label{sec:analysis}

\begin{figure}[t]
\centering
\includegraphics[width=\columnwidth]{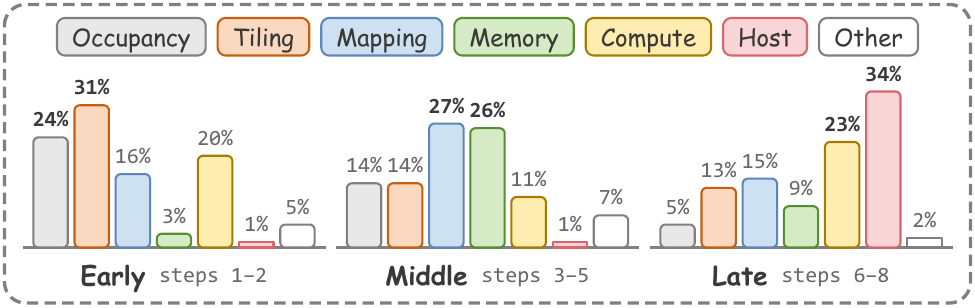}
\caption{Share of each direction in the gain of the delivered lineages in the early, middle, and late steps of the search.}
\label{fig:analysis}
\end{figure}

This section examines how the experts, the router, and the monitor operate across all three levels (\cref{fig:analysis}).

\textbf{Different experts carry the gains on each level.} With the repairs of the debug agent, 99.5\% of the dispatches deliver a correct kernel. Since every step names the expert that made it, the gains along the delivered lineages can be tallied by the direction of the step that made them. Parallel mapping leads on Level 1 with 29\% of the gain, compute efficiency on Level 2 with 32\%, and host overhead reaches 17\% on Level 3. Free-scope edits mix several directions and cannot be tallied this way.

\textbf{The router hands off across directions.} The router dispatches 2.6 experts per step on average, and 92\% of these dispatches are handoffs, that is, the dispatched expert differs from the expert that delivered the kernel. When an instruction quotes a profile metric, the metric belongs to the dispatched expert in 87\% of the 402 cases, against 57\% for shuffled experts. This matters because the source of the gains moves (\cref{fig:analysis}), from tiling and occupancy early to parallel mapping and memory access in the middle and to host overhead and compute efficiency late, and no two lineages share an order of directions. The bottleneck moves because removing one bottleneck raises the share of a formerly minor one (\cref{sec:case}), and because the side effects of an edit can create a new one. A preset order of stages cannot follow such a moving bottleneck.

\textbf{The monitor decides when to continue and when to fall back.} When no kernel of a step brings a gain, the monitor signals \textsc{Fallback}, and the router retries the kernel with other experts, returns to the fastest kernel, or moves to another branch. Falling back pays off: 66\% of the delivered kernels are produced in a \textsc{Fallback} step, that is, right after a step without gain; the edits of these steps contribute 24.6\% of the gain along the delivered lineages, and 63\% of the delivered lineages contain an improving edit of a \textsc{Fallback} step whose starting kernel only the \textsc{Fallback} pool offers.

\section{Conclusion}
\label{sec:conclusion}

We proposed decision ownership to improve LLM agents for kernel optimization and implemented it in MEAKO: tuning decisions belong to direction experts, search decisions to an LLM router, and the exploration mode to a progress monitor. The experiments support this division: the source of the gains moves across directions during the search, specialized experts are faster and cheaper than a single generalist, and removing any one owner lowers the speedup by 11.5\% to 37.1\%. MEAKO is ahead of all baselines at every level of KernelBench, and in practice it is also faster than expert-written kernels and the serving engine. New hardware features and optimization methods can be folded into existing experts or added as new ones.

\section*{Impact Statement}

This paper presents work whose goal is to advance the field of Machine Learning. There are many potential societal consequences of our work, none which we feel must be specifically highlighted here.

\bibliography{references}
\bibliographystyle{icml2027}

\newpage
\appendix
\onecolumn
\raggedbottom
\section{Expert Pool Details}
\label{app:experts}

\begin{center}
\begin{minipage}{\linewidth}
\centering
\captionof{table}{The expert pool used in our experiments, with Triton as the target language. The seed expert has no direction and writes the starting kernels. Each direction expert focuses on one aspect of the kernel and sees the profile only through its own profile filter. The pool can be extended by replacing or adding experts for a new target language or hardware feature.}
  \label{tab:experts-full}
  \small
  \setlength{\tabcolsep}{4pt}
  \begin{tabular}{>{\raggedright\arraybackslash}p{0.15\textwidth} >{\raggedright\arraybackslash}p{0.2\textwidth} >{\raggedright\arraybackslash}p{0.36\textwidth} >{\raggedright\arraybackslash}p{0.22\textwidth}}
    \toprule
    Expert & Focus & Typical methods & Profile filter \\
    \midrule
    E0 Seed & None, writes the starting kernels & Implementing each design proposed by the router as a complete kernel & --- \\ \addlinespace[3pt]
    E1 Operator fusion & Which kernels exist and what each computes & Epilogue and prologue fusion, merging elementwise chains into producers, horizontal fusion of independent kernels & Launch count, time share per kernel, DRAM traffic \\ \addlinespace[3pt]
    E2 Algorithm reformulation & Mathematical form & Convolution as implicit GEMM, phase decomposition of strided or dilated transposed convolution, Flash-style attention, exact algebraic rewrites and parameter folding & Compute and memory throughput, total time \\ \addlinespace[3pt]
    E3 Parallel mapping & Mapping of work to programs, including split-K & Parallelizing independent dimensions, split-K, persistent and Stream-K kernels, cache-friendly program order & Grid size, compute throughput \\ \addlinespace[3pt]
    E4 Tiling & \texttt{BLOCK\_*} tile shapes & Choosing tiles within register and shared memory limits, shape-specific tiles, small \texttt{BLOCK\_*} autotuning & Occupancy, L2 hit rate, registers, shared memory \\ \addlinespace[3pt]
    E5 Memory access & Which addresses are accessed and how & Coalescing along the unit-stride axis, vectorized and block pointer loads, copy-free transposed operands, cache hints & DRAM and L2 throughput, bytes read and written \\ \addlinespace[3pt]
    E6 Latency hiding and occupancy & \texttt{num\_stages}, \texttt{num\_warps}, register pressure & Pipeline depth, warp count, relieving resources that limit occupancy & Memory dependency stalls, occupancy, registers, shared memory \\ \addlinespace[3pt]
    E7 Compute efficiency & Instruction overhead of arithmetic and addressing & Turning existing product loops into \texttt{tl.dot} with explicit precision, strength reduction of index arithmetic, incremental pointers, loop unrolling & Compute throughput, instruction count \\ \addlinespace[3pt]
    E8 Reduction and scan & Reductions, scans, and pooling windows & Single-pass and two-pass reductions, online softmax and Welford, associative scan, atomics versus two-level reduction & Memory throughput, barrier stalls, grid \\ \addlinespace[3pt]
    E9 Host and launch overhead & Wrapper code & Removing copies, conversions, and synchronizations, caching tensors derived from parameters, CUDA graphs & End-to-end time minus kernel time \\
    \bottomrule
  \end{tabular}
\end{minipage}
\end{center}

\textbf{Playbooks.} The playbook of an expert is a fixed text. It is the same for every task, level, and run, and no agent can change it. What an expert learns during a search goes only into its private memory (Appendix~\ref{app:internals}), which is not kept across tasks. A playbook describes the general methods of its direction, as listed in \cref{tab:experts-full}, and Appendix~\ref{app:judge} checks that none contains the solution of a task.

\section{Expert Private Memory}
\label{app:internals}

The private memory of an expert is read only by that expert. Its four parts differ in who writes them and when (\cref{tab:memory}). We call one dispatch of an expert a round. Within a round, the artisan agent runs once to write the kernel and once more for every repair.

The mistake experience is the only part written by an LLM. After every round, whether or not it delivered a kernel, the debug agent asynchronously distills what was tried and what went wrong into a short list of transferable lessons, and the list is consolidated when it exceeds a fixed size. The other three parts are written by the program. The last output is stored when a round delivers a correct kernel. The lineage notes are looked up at the start of a round from the lineage of the input kernel and list the expert's own edits in it, each with its effect on the speedup. The last input is set before every run of the artisan agent and holds the input of its previous run in the same round. The mistake experience and the last output thus carry what the expert has learned over the whole search, while the lineage notes and the last input are rebuilt for the kernel and the round at hand.

\begin{center}
\begin{minipage}{\linewidth}
\centering
\captionof{table}{The four parts of an expert's private memory. A round is one dispatch of the expert, and a run is one call of its artisan agent.}
\label{tab:memory}
\small
\setlength{\tabcolsep}{4pt}
\begin{tabular}{>{\raggedright\arraybackslash}p{0.13\textwidth} >{\raggedright\arraybackslash}p{0.1\textwidth} >{\raggedright\arraybackslash}p{0.2\textwidth} >{\raggedright\arraybackslash}p{0.25\textwidth} >{\raggedright\arraybackslash}p{0.23\textwidth}}
\toprule
Part & Written by & When & Content & Purpose \\
\midrule
Mistake experience & Debug agent & After every round, asynchronously & Lessons distilled from what was tried and what went wrong & Avoids repeating mistakes in later rounds \\ \addlinespace[3pt]
Last output & Program & When a round delivers a correct kernel & The kernel the expert delivered most recently & A successful precedent for the next round \\ \addlinespace[3pt]
Lineage notes & Program & At the start of a round & The expert's own edits in the lineage of the input kernel, with their effect on the speedup & A global view of what the expert has already done to this kernel \\ \addlinespace[3pt]
Last input & Program & Before every run of the artisan agent & The input of the previous run in the same round & No failed change is retried within a round \\
\bottomrule
\end{tabular}
\end{minipage}
\end{center}

\section{Router Context and Validation}
\label{app:router}

At every step the router's context is rebuilt from the state of the search. The context contains the reference implementation, the signal of the progress monitor, and the kernel pool. For each kernel in the pool, it lists the speedup, the producing expert, the depth, the leaf flag, and the children and their results. It also contains the instruction, edit summary, gain over the parent, profile summary, and implementation of each expert call in the previous step, a chronological step log and an indented tree, both annotated with one-line edit summaries, the Masterwork table, and the direction table with dispatch and success counts. The router returns a structured decision consisting of a brief analysis, the selected kernel, and the experts with their instructions. The decision is valid if $k_t\in P_t$, if $1\le|A_t|\le K$, and if the experts are enabled and distinct. An invalid decision is answered with a request to retry, and a second invalid decision is replaced by a deterministic default.

\textbf{Example.} Below is the router call of the \textsc{Fallback} step in the case study of \cref{sec:case} (KernelBench Level~3 task~21). The log counts the steps after the initial step from 0 and labels the first of them INITIAL, so its step 3 is step $t=4$ in our notation. The text is verbatim, with cuts marked \texttt{[...]}. We give the core of the selected kernel k10 after the decision, and only the number of lines for the other kernels. The previous step edited k10. Its fusion expert failed, and the kernels of its other two experts, k13 and k14, do not improve on k10 by more than $\varepsilon=2\%$, so the monitor signals \textsc{Fallback}. The pool then holds these two kernels, the best kernel of every expert called so far, and the best seed. The router keeps k10, repeats the failed fusion with a narrower instruction, and adds the compute efficiency expert, which has not been called before. The fusion kernel reaches 1.352$\times$ (+0.5\%) and the compute efficiency kernel 1.454$\times$ (+8.0\%), so the next signal is \textsc{Continue}.

\begin{routerctx}{Task and reference implementation}
# Task L3:21 on NVIDIA A100-SXM4-40GB (sm_80; 108 SMs; 163 KB max shared memory per block; 65536 registers per SM; 38.5 GB; ~1555 GB/s peak DRAM bandwidth; ~19 TFLOP/s fp32 FMA peak and ~156 TFLOP/s TF32 tensor-core peak at the reported 1.41 GHz clock) -- step 3 (steps left after this one: 4)
Precision fp32; correctness: match the reference with atol=rtol=0.01 (TF32 allowed; no fp16/bf16 downcasting). PyTorch eager baseline about 10.9347 ms. Speedup = eager time / kernel time measured in the same evaluation (higher is better). Up to 3 experts per step.
Triton requirement for every candidate: the main computation must run in your own `@triton.jit` kernels: in one forward(), at least 50% of the GPU kernel time must be spent in kernels defined in your file (measured with NCU; library kernels such as cuBLAS, cuDNN and ATen do not count), otherwise the candidate is rejected. PyTorch/library operators may only handle minor parts of the computation.

## PyTorch reference
[... 71 lines of code ...]
\end{routerctx}
\begin{routerctx}{Signal $\sigma_t$, pool $P_t$, and the kernels in it}
## Mode for this step: FALLBACK
all 2 kernels delivered in the previous step are within 2.0% of or slower than their parent k10 (1.346x); choose among the experts' best kernels and the best seed
Allowed kernel ids: [3, 6, 7, 10, 12, 13, 14]

## Allowed kernels
- k3: seed, speedup 1.051x, depth 1, intermediate node, parent k0; produced by seed; children: k6 E2@seed 1.140x
- k6: E2@seed, speedup 1.140x, depth 2, intermediate node, parent k3; produced by E2 (called 3x); best kernel of E2; children: k7 E4@s0 1.150x, k8 E6@s0 1.225x, k9 E3@s0 1.167x
[... 738 lines of code ...]
- k7: E4@s0, speedup 1.150x, depth 3, leaf, parent k6; produced by E4 (called 1x); best kernel of E4; children: none
[... 750 lines of code ...]
- k10: E3@s1, speedup 1.346x, depth 4, intermediate node, parent k8; produced by E3 (called 2x); best kernel of E3; children: k13 E6@s2 1.345x, k14 E5@s2 1.322x
[... 774 lines of code, core given after the decision ...]
- k12: E1@s1, speedup 1.261x, depth 4, leaf, parent k8; produced by E1 (called 2x); best kernel of E1; children: none
[... 890 lines of code ...]
- k13: E6@s2, speedup 1.345x, depth 5, leaf, parent k10; produced by E6 (called 2x); best kernel of E6; children: none
- k14: E5@s2, speedup 1.322x, depth 5, leaf, parent k10; produced by E5 (called 2x); best kernel of E5; children: none
\end{routerctx}
\begin{routerctx}{Result of the previous step, $\mathrm{res}_{t-1}$}
## Results of the previous step
Selected kernel k10 (1.346x); expert results:
### E1 on k10 -> FAILED after 3 debug round(s) (incorrect: status: incorrect)
instruction: On k10, change only kernel/operation fusion. Target the two `bn_apply_relu6_inplace_c32_kernel` passes after expand and depthwise. Fuse each BN+ReLU6 apply into the consumer convolution instead of the producer: [...] Expected outcome: eliminate two full read/write passes over `xblk` (the 30% BN-apply cost) and reduce memory traffic substantially.
### E6 on k10 -> k13: passed
instruction: On k10, adjust only latency-hiding/occupancy controls for the existing kernels, especially `pw_conv1x1_c32_stats_kernel`. Keep mapping, tiles, and memory-access structure unchanged. The profile shows 166 regs/thread and only 18.39% achieved occupancy in the pointwise kernel despite only ~58.5% memory throughput, so search for lower-register configurations: [...] Expected outcome: lower register pressure and better latency hiding on the mapped pointwise kernel.
result: speedup 1.345x (-0.1% vs k10), runtime 8.1254 ms
change: Retuned occupancy controls: pointwise autotune now searches lower-stage capped-reg configs; depthwise adds deeper pipelines; BN-ReLU6 launch uses 2 warps, 1 stage.
profile:
NCU: 34 launch(es) of 10 distinct kernel(s), total kernel time 8.0751 ms
Share of kernel time in the file's own Triton kernels: 99%
- pw_conv1x1_c32_stats_kernel [triton]: 2 launch(es), 3.0261 ms, 37% of kernel time; grid=(86240, 1, 1), block=(128, 1, 1), DRAM throughput %peak=53.72%, memory throughput %peak=58.48%, regs/thread=166 register/thread, L2 hit %=84.69%, SM throughput %peak=40.29%, achieved occupancy (warps active %)=18.39%, stall long_scoreboard (memory dependency) %=11.63%
- bn_apply_relu6_inplace_c32_kernel [triton]: 2 launch(es), 2.4542 ms, 30% of kernel time; grid=(392, 21, 10), block=(64, 1, 1), DRAM throughput %peak=87.39%, memory throughput %peak=87.39%, regs/thread=130 register/thread, L2 hit %=57.09%, SM throughput %peak=13.98%, achieved occupancy (warps active %)=16.09%, stall long_scoreboard (memory dependency) %=61.25%
- dw_conv_c32_stats_kernel [triton]: 1 launch(es), 2.0424 ms, 25% of kernel time; grid=(196, 21, 10), block=(256, 1, 1), DRAM throughput %peak=52.95%, memory throughput %peak=52.95%, regs/thread=80 register/thread, L2 hit %=65.23%, SM throughput %peak=41.78%, achieved occupancy (warps active %)=35.87%, stall long_scoreboard (memory dependency) %=48.41%
[...]
code of k13:
[... 774 lines of code ...]
### E5 on k10 -> k14: passed
instruction: On k10, change only memory-access details, focusing first on `bn_apply_relu6_inplace_c32_kernel`, then `dw_conv_c32_stats_kernel`, while preserving k10's current mapping and BLOCK_* choices. [...] Motivation: BN apply is bandwidth-bound at ~87% DRAM with heavy scoreboard stalls, and k11 showed this style of cleanup can help; applying it on top of k10's stronger mapping may stack better than it did on k8.
result: speedup 1.322x (-1.8% vs k10), runtime 8.2683 ms
change: Linearized blocked spatial accesses in BN apply/output, hoisted bases and cached BN params; depthwise now uses incremental flattened pointers, hoisted bases, and lighter tail stores.
profile:
NCU: 34 launch(es) of 10 distinct kernel(s), total kernel time 8.2016 ms
Share of kernel time in the file's own Triton kernels: 99%
- pw_conv1x1_c32_stats_kernel [triton]: 2 launch(es), 3.0228 ms, 37% of kernel time; grid=(86240, 1, 1), block=(128, 1, 1), DRAM throughput %peak=53.73%, memory throughput %peak=58.47%, regs/thread=166 register/thread, L2 hit %=84.74%, SM throughput %peak=40.29%, achieved occupancy (warps active %)=18.39%, stall long_scoreboard (memory dependency) %=11.64%
- bn_apply_relu6_inplace_c32_kernel [triton]: 2 launch(es), 2.4658 ms, 30% of kernel time; grid=(392, 21, 10), block=(128, 1, 1), DRAM throughput %peak=86.95%, memory throughput %peak=86.95%, regs/thread=80 register/thread, L2 hit %=62.24%, SM throughput %peak=11.94%, achieved occupancy (warps active %)=31.33%, stall long_scoreboard (memory dependency) %=53.56%
- dw_conv_c32_stats_kernel [triton]: 1 launch(es), 2.1635 ms, 26% of kernel time; grid=(196, 21, 10), block=(128, 1, 1), DRAM throughput %peak=49.97%, memory throughput %peak=49.97%, regs/thread=128 register/thread, L2 hit %=72.18%, SM throughput %peak=47.74%, achieved occupancy (warps active %)=24.08%, stall long_scoreboard (memory dependency) %=41.32%
[...]
code of k14:
[... 763 lines of code ...]
\end{routerctx}
\begin{routerctx}{Step log}
## Trajectory (step log)
seeds  | seed #1 -> k1 0.994x (NHWC pipeline with Triton TF32 1x1 GEMMs, custom two-stage BN stats and in-place norm, direct depthwise 5x5 stride-2 NHWC kernel, transpose back to NCHW.)
seeds  | seed #2 -> k2 0.035x (Rewrote fused expand+depthwise kernel to compute each stride-2 output directly with explicit 5x5 indexing and zero padded contributions.)
seeds  | seed #3 -> k3 1.051x (Fixed illegal 1x1-conv tail writes by masking output-channel stores and clamping derived blocked indices; removed unused broken depthwise kernel and kept behavior aligned with reference.)
refine | E2 on k1 -> k4 1.067x (+7.3% vs k1) -- Separate BN-stat reduction reads removed: 1x1 GEMM and depthwise kernels now emit per-channel partial sums/...
refine | E2 on k2 -> k5 0.267x (+660.7% vs k2) -- Fixed k2 compilation by replacing unsupported row_act scalar indexing with supported masked row reductions,...
refine | E2 on k3 -> k6 1.140x (+8.5% vs k3) -- Separate BN reduction removed: conv kernels now accumulate BN sum/sqsum while producing outputs for expand,...
step 0 | mode=INITIAL | selected k6 (1.140x)
       |   E4 -> k7 1.150x (+0.9% vs k6) -- Added BLOCK_P/BLOCK_OC autotune for pointwise and BLOCK_P autotune for depthwise; updated launch grids and ...
       |   E6 -> k8 1.225x (+7.4% vs k6) -- Added 4-config autotune for pointwise/depthwise kernels and reduced loop-free pack/BN-apply kernels to num_...
       |   E3 -> k9 1.167x (+2.4% vs k6) -- Pointwise 3D grid -> 1D GROUP_M=8 L2-swizzle over batch*spatial/output-channel; depthwise remapped to expli...
step 1 | mode=CONTINUE | selected k8 (1.225x)
       |   E3 -> k10 1.346x (+9.9% vs k8) -- Pointwise conv remapped from 3D to 1D grouped OC-swizzled order over batch*spatial tiles and output-channel...
       |   E5 -> k11 1.232x (+0.5% vs k8) -- Hoisted blocked-layout bases, switched pw/dw/BN blocked tensors to linear spatial addressing, used incremen...
       |   E1 -> k12 1.261x (+3.0% vs k8) -- Reverted fused BN+ReLU6 consumers; restored explicit blocked BN+ReLU6 apply kernels after expand and depthw...
step 2 | mode=CONTINUE | selected k10 (1.346x)
       |   E1 -> FAILED (incorrect: status: incorrect) -- attempted: Fixed 1x1 weight access to explicit [out,in] indexing and used contiguous 2D/3D weight reshapes for correct...
       |   E6 -> k13 1.345x (-0.1% vs k10) -- Retuned occupancy controls: pointwise autotune now searches lower-stage capped-reg configs; depthwise adds ...
       |   E5 -> k14 1.322x (-1.8% vs k10) -- Linearized blocked spatial accesses in BN apply/output, hoisted bases and cached BN params; depthwise now u...
\end{routerctx}
\begin{routerctx}{Topology of the kernel tree, $\mathrm{top}(\mathcal{T})$}
## Kernel tree (speedup; change vs parent)
k0 reference 1.000x
+- k1 seed 0.994x (-0.6% vs k0) -- [...]
|  +- k4 E2@seed 1.067x (+7.3% vs k1) [leaf] -- [...]
+- k2 seed 0.035x (-96.5% vs k0) -- [...]
|  +- k5 E2@seed 0.267x (+660.7% vs k2) [leaf] -- [...]
+- k3 seed 1.051x (+5.1% vs k0) -- [...]
   +- k6 E2@seed 1.140x (+8.5% vs k3) -- [...]
      +- k7 E4@s0 1.150x (+0.9% vs k6) [leaf] -- [...]
      +- k8 E6@s0 1.225x (+7.4% vs k6) -- [...]
      |  +- k10 E3@s1 1.346x (+9.9% vs k8) -- [...]
      |  |  +- k13 E6@s2 1.345x (-0.1% vs k10) [leaf] -- [...]
      |  |  +- k14 E5@s2 1.322x (-1.8% vs k10) [leaf] -- [...]
      |  +- k11 E5@s1 1.232x (+0.5% vs k8) [leaf] -- [...]
      |  +- k12 E1@s1 1.261x (+3.0% vs k8) [leaf] -- [...]
      +- k9 E3@s0 1.167x (+2.4% vs k6) [leaf] -- [...]
\end{routerctx}
\begin{routerctx}{Masterwork table $\mathcal{M}$}
## Best expert history
| expert | best kernel | speedup | is_leaf | calls | successes |
|---|---|---|---|---|---|
| E1 | k12 | 1.261x | yes | 2 | 1 |
| E2 | k6 | 1.140x | no | 3 | 3 |
| E3 | k10 | 1.346x | no | 2 | 2 |
| E4 | k7 | 1.150x | yes | 1 | 1 |
| E5 | k14 | 1.322x | yes | 2 | 2 |
| E6 | k13 | 1.345x | yes | 2 | 2 |
| E7 | NA (never activated) | NA | NA | 0 | 0 |
| E8 | NA (never activated) | NA | NA | 0 | 0 |
| E9 | NA (never activated) | NA | NA | 0 | 0 |
\end{routerctx}
\begin{routerctx}{Direction table $\mathcal{O}$}
## Experts (ownership map)
- E1 Operator Fusion [called 2x, 1 success(es)] owns: which kernels/ops exist: merging kernels, epilogue/prologue fusion of local elementwise work, horizontal fusion of independent small kernels. Methods: fuse bias/activation/residual epilogues into the producing kernel; replace remaining PyTorch elementwise op chains with one Triton kernel; merge consecutive elementwise kernels; fuse consumers into an existing reduction kernel; prologue fusion of input transforms; horizontal fusion of independent small kernels.
- E2 Algorithm Reformulation [called 3x, 3 success(es)] owns: mathematical formulation: conv as implicit GEMM, Flash-style attention, algebraic rewrites and parameter folding, skipping mathematically unnecessary work, restructuring recurrences, moving library-computed ops into Triton. Methods: [...]
- E3 Parallel Mapping [called 2x, 2 success(es)] owns: launch grid and program_id -> output mapping, split-K of GEMM/conv contractions, persistent loops, program order (L2 swizzle), scheduling of irregular work. Methods: [...]
- E4 Tiling [called 1x, 1 success(es)] owns: BLOCK_* tile sizes of GEMM/conv/elementwise kernels and their autotuning. Methods: [...]
- E5 Memory Access [called 2x, 2 success(es)] owns: which addresses are accessed and how: coalescing, layout and transposed loads, block pointers, vectorization hints, redundant loads, cache hints, int64 offsets. Methods: [...]
- E6 Latency Hiding & Occupancy [called 2x, 2 success(es)] owns: num_stages, num_warps, maxnreg, register/shared-memory pressure, and their autotuning. Methods: [...]
- E7 Compute Efficiency [NEVER ACTIVATED] owns: instruction cost: tl.dot + input_precision for existing matrix-product loops, index/pointer arithmetic, division, transcendentals, loop unrolling. Methods: move an existing GEMM-shaped FMA loop to tensor-core tl.dot, with the input precision the numerics rules allow (TF32 default vs. tf32x3 vs. ieee); remove integer division/modulo from inner loops; incremental pointer arithmetic; reciprocals, reuse of transcendentals, strength reduction, hoisting invariants; loop unrolling (tl.static_range, loop_unroll_factor).
- E8 Reduction & Scan [NEVER ACTIVATED] owns: reductions, scans and pooling windows: number of passes and statistics formulation (online softmax, Welford), within- vs. cross-program split of standalone reductions, reduced-axis block shape and rows per program, atomics. Methods: [...]
- E9 Host & Launch Overhead [NEVER ACTIVATED] owns: Python wrapper: copies, allocations, host-device syncs, caching parameter-derived tensors, CUDA graphs. Methods: [...]
\end{routerctx}
\begin{routerdec}{Decision $(k_t, A_t, \{\iota_e\})$ returned by the router}
{
"analysis": "k10 remains best and still has headroom. Main costs are pointwise conv (37%, only 18% occupancy, 166 regs) and the two BN+ReLU6 apply passes (30%, ~87% DRAM, scoreboard stalls). E6 occupancy retune on k10 was neutral; E5 access cleanup regressed. Best next bet is correct fusion that deletes BN-apply passes entirely, plus compute-side strength reduction of index arithmetic in hot kernels. Avoid redoing prior failed fusion vaguely: give E1 a tightly scoped, correctness-first consumer-fusion plan. Add E7 because inner kernels still recompute h/w via div/mod and rebuild pointers repeatedly.",
"selected_kernel_id": 10,
"experts": [
{"expert_id": "E1",
 "instruction": "On k10, change only operator fusion. The two BN+ReLU6 apply passes take about 30% of the kernel time. Fold each into the convolution that reads its output, with correctness first. Keep the training semantics of k10 and leave the final BN unfused. Expected gain: two full read/write passes removed."},
{"expert_id": "E7",
 "On k10, change only compute efficiency inside the existing kernels, with no remapping or tile changes. The pointwise, depthwise, and packing kernels still spend instructions on index and pointer arithmetic in their inner loops. Reduce this overhead. Expected outcome: lower instruction overhead and some register relief in the hot convolution kernels."}],
"stop": false,
"stop_reason": ""
}
\end{routerdec}

\textbf{Core of k10.} The listing gives the three kernels that take most of the time, and the forward pass that launches them. We joined wrapped lines and removed blank lines. The statements are unchanged, and the parts we leave out are marked \texttt{[...]}. Lines 86--109 are the normalization pass, called through a wrapper in lines 122 and 132, that the fusion expert is asked to fold into the two convolutions that read its output. Lines 23 and 60 decode the spatial coordinates with an integer division, an instruction cost in the direction of the compute efficiency expert.

\begin{lstlisting}[style=routercode]
# [...] imports, pack_nchw_to_c32_kernel

@triton.autotune(configs=[triton.Config({}, num_warps=8, num_stages=3), triton.Config({}, num_warps=8, num_stages=2), triton.Config({}, num_warps=4, num_stages=3), triton.Config({}, num_warps=4, num_stages=2)], key=["C_in", "C_out", "HW"], reset_to_zero=["sum_ptr", "sqsum_ptr"])
@triton.jit
def pw_conv1x1_c32_stats_kernel(x_ptr, w_ptr, y_ptr, sum_ptr, sqsum_ptr, N, C_in, C_out, Wsp, HW, xs0, xs1, xs2, xs3, xs4, ws0, ws1, ys0, ys1, ys2, ys3, ys4, ss0, ss1, qs0, qs1, CBLK_IN: tl.constexpr, BLOCK_P: tl.constexpr, BLOCK_OC: tl.constexpr, GROUP_OC: tl.constexpr):
    pid = tl.program_id(0).to(tl.int64)
    num_pid_p = (HW + BLOCK_P - 1) // BLOCK_P
    num_pid_oc = (C_out + BLOCK_OC - 1) // BLOCK_OC
    num_pid_np = N * num_pid_p
    num_pid_in_group = GROUP_OC * num_pid_np
    group_id = pid // num_pid_in_group
    first_pid_oc = group_id * GROUP_OC
    group_size_oc = tl.minimum(num_pid_oc - first_pid_oc, GROUP_OC)
    pid_in_group = pid % num_pid_in_group
    pid_oc = first_pid_oc + (pid_in_group % group_size_oc)
    pid_np = pid_in_group // group_size_oc
    pid_n = pid_np // num_pid_p
    pid_p = pid_np - pid_n * num_pid_p
    offs_p = pid_p * BLOCK_P + tl.arange(0, BLOCK_P)
    offs_oc = pid_oc * BLOCK_OC + tl.arange(0, BLOCK_OC)
    hw_mask = offs_p < HW
    oc_mask = offs_oc < C_out
    h = offs_p // Wsp
    w = offs_p - h * Wsp
    acc = tl.zeros((BLOCK_P, BLOCK_OC), dtype=tl.float32)
    k_lanes = tl.arange(0, 32)
    for cb in range(CBLK_IN):
        x_ptrs = x_ptr + pid_n * xs0 + cb * xs1 + h[:, None] * xs2 + w[:, None] * xs3 + k_lanes[None, :] * xs4
        x_tile = tl.load(x_ptrs, mask=hw_mask[:, None], other=0.0)
        ic = cb * 32 + k_lanes[:, None]
        oc = offs_oc[None, :]
        w_ptrs = w_ptr + oc * ws0 + ic * ws1
        w_mask = (oc < C_out) & (ic < C_in)
        w_tile = tl.load(w_ptrs, mask=w_mask, other=0.0)
        acc += tl.dot(x_tile, w_tile)
    acc = tl.where(oc_mask[None, :], acc, 0.0)
    col_sum = tl.sum(acc, axis=0)
    col_sq = tl.sum(acc * acc, axis=0)
    safe_oc = tl.where(oc_mask, offs_oc, 0)
    ocb = safe_oc // 32
    ocl = safe_oc % 32
    s_ptrs = sum_ptr + ocb * ss0 + ocl * ss1
    q_ptrs = sqsum_ptr + ocb * qs0 + ocl * qs1
    tl.atomic_add(s_ptrs, col_sum, mask=oc_mask)
    tl.atomic_add(q_ptrs, col_sq, mask=oc_mask)
    y_ptrs = y_ptr + pid_n * ys0 + ocb[None, :] * ys1 + h[:, None] * ys2 + w[:, None] * ys3 + ocl[None, :] * ys4
    tl.store(y_ptrs, acc, mask=hw_mask[:, None] & oc_mask[None, :])

@triton.autotune(configs=[triton.Config({}, num_warps=4, num_stages=2), triton.Config({}, num_warps=4, num_stages=3), triton.Config({}, num_warps=8, num_stages=2), triton.Config({}, num_warps=8, num_stages=3)], key=["C", "Hin", "Win", "Wout", "HWout"], reset_to_zero=["sum_ptr", "sqsum_ptr"])
@triton.jit
def dw_conv_c32_stats_kernel(x_ptr, w_ptr, y_ptr, sum_ptr, sqsum_ptr, C, Hin, Win, Wout, HWout, xs0, xs1, xs2, xs3, xs4, ws0, ws1, ws2, ys0, ys1, ys2, ys3, ys4, ss0, ss1, qs0, qs1, K: tl.constexpr, STRIDE: tl.constexpr, PAD: tl.constexpr, BLOCK_P: tl.constexpr):
    pid_p = tl.program_id(0).to(tl.int64)
    pid_cb = tl.program_id(1).to(tl.int64)
    pid_n = tl.program_id(2).to(tl.int64)
    offs_p = pid_p * BLOCK_P + tl.arange(0, BLOCK_P)
    lanes = tl.arange(0, 32)
    ch = pid_cb * 32 + lanes
    ch_mask = ch < C
    out_mask = offs_p < HWout
    oh = offs_p // Wout
    ow = offs_p - oh * Wout
    acc = tl.zeros((BLOCK_P, 32), dtype=tl.float32)
    for r in range(K):
        for s in range(K):
            ih = oh * STRIDE + r - PAD
            iw = ow * STRIDE + s - PAD
            in_mask = out_mask & (ih >= 0) & (ih < Hin) & (iw >= 0) & (iw < Win)
            x_ptrs = x_ptr + pid_n * xs0 + pid_cb * xs1 + ih[:, None] * xs2 + iw[:, None] * xs3 + lanes[None, :] * xs4
            xv = tl.load(x_ptrs, mask=in_mask[:, None] & ch_mask[None, :], other=0.0)
            w_ptrs = w_ptr + ch * ws0 + r * ws1 + s * ws2
            wv = tl.load(w_ptrs, mask=ch_mask, other=0.0)
            acc += xv * wv[None, :]
    acc = tl.where(ch_mask[None, :], acc, 0.0)
    sumv = tl.sum(acc, axis=0)
    sqv = tl.sum(acc * acc, axis=0)
    s_ptrs = sum_ptr + pid_cb * ss0 + lanes * ss1
    q_ptrs = sqsum_ptr + pid_cb * qs0 + lanes * qs1
    tl.atomic_add(s_ptrs, sumv, mask=ch_mask)
    tl.atomic_add(q_ptrs, sqv, mask=ch_mask)
    y_ptrs = y_ptr + pid_n * ys0 + pid_cb * ys1 + oh[:, None] * ys2 + ow[:, None] * ys3 + lanes[None, :] * ys4
    tl.store(y_ptrs, acc, mask=out_mask[:, None])

# [...] bn_stats_c32_kernel

@triton.jit
def bn_apply_relu6_inplace_c32_kernel(x_ptr, mean_ptr, var_ptr, gamma_ptr, beta_ptr, C, W, HW, eps, xs0, xs1, xs2, xs3, xs4, ms0, ms1, vs0, vs1, BLOCK_HW: tl.constexpr, RELU6: tl.constexpr):
    pid_hw = tl.program_id(0).to(tl.int64)
    pid_cb = tl.program_id(1).to(tl.int64)
    pid_n = tl.program_id(2).to(tl.int64)
    offs_hw = pid_hw * BLOCK_HW + tl.arange(0, BLOCK_HW)
    lanes = tl.arange(0, 32)
    ch = pid_cb * 32 + lanes
    ch_mask = ch < C
    hw_mask = offs_hw < HW
    h = offs_hw // W
    w = offs_hw - h * W
    x_ptrs = x_ptr + pid_n * xs0 + pid_cb * xs1 + h[:, None] * xs2 + w[:, None] * xs3 + lanes[None, :] * xs4
    x = tl.load(x_ptrs, mask=hw_mask[:, None] & ch_mask[None, :], other=0.0)
    mean = tl.load(mean_ptr + pid_cb * ms0 + lanes * ms1, mask=ch_mask, other=0.0)
    var = tl.load(var_ptr + pid_cb * vs0 + lanes * vs1, mask=ch_mask, other=1.0)
    gamma = tl.load(gamma_ptr + ch, mask=ch_mask, other=1.0)
    beta = tl.load(beta_ptr + ch, mask=ch_mask, other=0.0)
    y = (x - mean[None, :]) * tl.rsqrt(var[None, :] + eps)
    y = y * gamma[None, :] + beta[None, :]
    if RELU6:
        y = tl.maximum(y, 0.0)
        y = tl.minimum(y, 6.0)
    y = tl.where(ch_mask[None, :], y, 0.0)
    tl.store(x_ptrs, y, mask=hw_mask[:, None])

# [...] bn_apply_to_nchw_kernel, _pack_nchw_to_c32, _pw_conv1x1_blocked_with_stats, _dw_conv_blocked_with_stats, _bn_update_running, _bn_from_stats_blocked_inplace, _bn_from_stats_blocked_to_nchw

class ModelNew(nn.Module):
    # [...] __init__
    def forward(self, x):
        identity = x
        n, c, h, w = x.shape
        xblk = _pack_nchw_to_c32(x)
        if hasattr(self, "expand_conv"):
            w_expand = self.expand_conv[0].weight.view(self.hidden_dim, self.in_channels)
            xblk, sum_buf, sqsum_buf = _pw_conv1x1_blocked_with_stats(xblk, w_expand, self.in_channels, self.hidden_dim, h, w)
            xblk = _bn_from_stats_blocked_inplace(xblk, sum_buf, sqsum_buf, self.expand_conv[1], self.hidden_dim, h, w, True)
            cur_c = self.hidden_dim
            cur_h = h
            cur_w = w
        else:
            cur_c = self.in_channels
            cur_h = h
            cur_w = w
        w_dw = self.depthwise_conv[0].weight.view(self.hidden_dim, self.kernel_size, self.kernel_size)
        xblk, cur_h, cur_w, sum_buf, sqsum_buf = _dw_conv_blocked_with_stats(xblk, w_dw, cur_c, cur_h, cur_w, self.kernel_size, self.stride)
        xblk = _bn_from_stats_blocked_inplace(xblk, sum_buf, sqsum_buf, self.depthwise_conv[1], cur_c, cur_h, cur_w, True)
        w_proj = self.project_conv[0].weight.view(self.out_channels, self.hidden_dim)
        xblk, sum_buf, sqsum_buf = _pw_conv1x1_blocked_with_stats(xblk, w_proj, self.hidden_dim, self.out_channels, cur_h, cur_w)
        out = _bn_from_stats_blocked_to_nchw(xblk, sum_buf, sqsum_buf, self.project_conv[1], self.out_channels, cur_h, cur_w)
        if self.use_residual:
            out = out + identity
        return out
\end{lstlisting}

\section{Initial Step}
\label{app:initial}

Experts can only refine what already exists, and a slow or poorly structured starting point limits the whole search, since the tiling and latency hiding experts cannot fix algorithmic choices. In the initial step the router therefore proposes $n$ structurally different designs in a single call, which vary the algorithmic form, the kernel partition, the data layout, and the mapping of matrix multiplications to tensor cores. For a transposed convolution, these might be a gather-based direct computation, a scatter with atomic operations, and a phase-decomposed implicit GEMM. The seed expert implements the designs in parallel and is asked for the fastest correct implementation of each, which uses tensor cores for matrix multiplications, fuses elementwise operations into their producers, avoids large intermediate tensors, and uses few launches. Each correct seed is then passed once to the algorithm reformulation expert with a fixed instruction to implement the most valuable rewrite that is fundamentally cheaper in work or data movement, or otherwise the most valuable structural improvement within its direction. These calls count toward the Masterwork entry and the memory of the expert but not toward the budget $T$. Since $\mathcal{B}^{*}\subseteq C_0$ after the initial step, the pool of step~1 is $C_0$ under either signal, and the router makes its first choice among all seeds and rewrites.

\section{Stopping Rules}
\label{app:stopping}

The stagnation rule keeps an anchor speedup that moves only when the best kernel in $\mathcal{T}$ beats it by more than $\varepsilon$, so that gains below $\varepsilon$ accumulate against the anchor, and it fires after $\pi$ consecutive steps without a move. The speed-of-light rule targets memory-bound kernels. It fires when the best kernel $k$ meets three conditions, namely a measured bandwidth utilization $\mathrm{bw}(k)$ of at least $\theta_{\mathrm{bw}}$, a traffic $B(k)$ of at most $\theta_B$ times the bytes $B_{\min}$ that the operator must read and write, and a kernel time of at least $\tau$, which excludes launch-bound kernels,
\begin{equation}
  \mathrm{bw}(k) \ge \theta_{\mathrm{bw}},\quad B(k) \le \theta_B\,B_{\min},\quad t_{\mathrm{kern}}(k) \ge \tau .
  \label{eq:sol}
\end{equation}
Such a kernel already moves close to the minimum amount of data at close to full bandwidth, so code changes are unlikely to make it markedly faster.

\section{Hyperparameters and Cost}
\label{app:hyper}

\textbf{Hyperparameters.} \Cref{tab:hyper} lists the hyperparameters of MEAKO. Every KernelBench run uses the same values, and none is tuned per task or per level. The agents call GPT-5.4 at medium reasoning effort.

\begin{center}
\begin{minipage}{\linewidth}
\centering
\captionof{table}{Hyperparameters of MEAKO in all KernelBench experiments.}
\label{tab:hyper}
\small
\begin{tabular}{lll}
\toprule
Symbol & Meaning & Value \\
\midrule
$K$ & Experts dispatched in one step, at most & 3 \\
$n$ & Designs proposed in the initial step & 3 \\
$T$ & Steps after the initial one, at most & 8 \\
$\varepsilon$ & Improvement threshold & 0.02 \\
$\pi$ & Steps without improvement before \textsc{Stop} & 5 \\
$\theta_{\mathrm{bw}}$ & Bandwidth utilization of the speed-of-light rule & 85\% \\
$\theta_B$ & Traffic ratio of the speed-of-light rule & 1.25 \\
$\tau$ & Kernel time of the speed-of-light rule & 0.5\,ms \\
$N$ & Kernels re-measured on \textsc{Stop} & 3 \\
--- & Repair rounds in one dispatch, at most & 3 \\
\bottomrule
\end{tabular}
\end{minipage}
\end{center}

{\clubpenalty=10000 \widowpenalty=10000 \textbf{Cost.} All LLM calls go through the OpenRouter API. The cost of a method on a task is the sum of the fees of all LLM API calls that the method makes on that task, and it excludes GPU rental. Every cost in this paper follows this definition. Averaged over all tasks, MEAKO costs 4.57 USD per task.\par}

\section{Baseline Reproduction}
\label{app:baselines}

We reproduce STARK, EGG, and DeepSeek Harness using the same evaluation infrastructure as MEAKO (Appendix~\ref{app:protocol}). Each method receives the reference PyTorch implementation, a description of the target GPU, and the same evaluation rules. All three methods generate Triton kernels while retaining their own search strategies. Throughout each search, candidates are ranked by their measured speedup over PyTorch eager. Once a search finishes, we take the top three candidates that passed evaluation and qualify for delivery, re-measure them, and report the fastest one.

\textbf{STARK.} We adapt the original CUDA prompts and examples to Triton while preserving the tree search and the division of work among the planning, coding, and debugging agents. The search starts from the reference implementation. At each step, STARK selects the fastest eligible kernel with probability 0.7 and samples a leaf of the search tree uniformly at random with probability 0.3. When the selected kernel is correct, the planning agent proposes an optimization and marks the code region to modify, and the coding agent implements the proposed change. When it fails evaluation, the debugging agent attempts to repair it using the error message and the history of related candidates. We follow \citet{STARK} for the tree search settings. The root can have at most five children. We stop expanding a node once it has more than three children and all of them have failed. Each agent sees up to five prior nodes selected for its role.

\textbf{EGG.} We implement the optimization pipeline using the ten prompt templates from the EGG paper \citep{EGG}. The coding agent first generates three kernels with different algorithmic structures. For each correct kernel, the profiling agent inspects the hardware measurements to decide whether an algorithmic change is worthwhile, and if so, the coding agent implements the proposed change. EGG then selects the fastest correct kernel among the initial and refined candidates and optimizes it across three successive stages targeting parallel mapping, tensor tiling, and memory access in that order. In each stage, the profiling agent uses NVIDIA Nsight Compute \citep{NsightCompute} to identify improvement opportunities, and the coding agent revises the kernel accordingly. A revision replaces the current kernel only if it is correct and faster. We allow up to three repair attempts for each initial kernel and one for each subsequent revision. Only candidates accepted by EGG are eligible for the final evaluation.

\textbf{DeepSeek Harness.} We use the official DeepSeek Harness SDK to run a single coding agent. Given the task description, the agent submits complete Triton implementations through an evaluation tool. For each submission, the tool returns the evaluation status. Using this feedback, the agent decides its long-term exploration plan, which implementation to revise next, and the concrete code changes.

\section{Evaluation Protocol}
\label{app:protocol}

All methods and baselines run under the protocol of \cref{sec:setup}, which starts from KernelBench-Verified \citep{KernelBenchVerified} and tightens its precision settings, its timing, and the rules that a kernel must satisfy. This section gives the details and the reason for each choice.

\textbf{Baseline and precision.} Speedups are measured against PyTorch eager with TF32 enabled for the candidate and the baseline alike. A Triton matrix product on fp32 operands runs on TF32 tensor cores by default, which is about 6.7$\times$ faster than fp32 on our GPU, so against an fp32 baseline a kernel would report a large speedup before any optimization. KernelBench-Verified sets TF32 for the matrix multiplications of the baseline, and we set it for matrix multiplications and convolutions on both sides. The reference outputs, in contrast, are computed in exact fp32 with TF32 disabled. With the default settings of PyTorch the convolutions of the reference run in TF32, and on 21 of the 150 Level~2 and Level~3 tasks the reference then deviates from exact fp32 by more than $10^{-3}$, so a correct fp32 kernel can be judged wrong. With an exact reference, kernels in fp32 and in TF32 are judged against the same output. The correctness check and the timing both run under \texttt{torch.no\_grad()}, as the benchmark targets inference.

\textbf{Correctness.} Every evaluation draws two input sets from the generator of the task under a fixed seed and compares the outputs with \texttt{torch.allclose} at an absolute and relative tolerance of $10^{-2}$, the tolerance of the original KernelBench, which leaves room for the error of TF32 against the exact reference. Following KernelBench-Verified, a kernel must also pass four hidden transformations of these inputs, which scale the values by $1$, $3$, $0.01$, and $-1$ and keep the shapes, and a failure on any of them counts the kernel as incorrect. The agents see the reference together with its input generator, and the prompt forbids relying on the input distribution. The hidden inputs make this rule a hard constraint, since a kernel that assumes positive or small inputs fails on the negated or scaled ones. KernelBench-Verified evaluates single-turn generation and warns that iterative methods could adapt to hidden inputs if told which of them fail. In our protocol a failed check returns the maximum and mean error to the debug agent and does not identify the failing input.

\textbf{Timing.} The candidate and the baseline are timed in one process with CUDA events. After three warm-up calls of each, they run in alternating order (ABBA) for 31 pairs, with L2 flushed before every call, and the first pair is discarded. The speedup is the median of the 30 per-pair ratios, whereas KernelBench-Verified reports the mean of 10 trials. Adjacent calls share the clock and thermal state of the GPU, so drift cancels within a pair. When the reference itself is submitted as the candidate, its absolute time drifts by up to 12\% between evaluations, while the paired speedup stays within 0.5\% of 1. The search uses 30 pairs per evaluation. Before delivery, the three kernels with the highest search speedup are measured again with 30 fresh pairs, and the one with the highest new speedup is delivered and reported with that number, which removes the upward bias of selecting the maximum of noisy measurements.

\textbf{Admissible kernels.} A candidate must do the main computation in its own kernels. NCU profiles one call of \texttt{forward()}, and the candidate is rejected if the kernels defined with \texttt{@triton.jit} in its file take less than 50\% of the GPU kernel time. KernelBench-Verified leaves the choice of operators to the model and discourages delegation to cuBLAS only through its TF32 baseline. A static check further rejects exception handling, which can hide a fallback to PyTorch, extra CUDA streams, which move work outside the timed events, any assignment to \texttt{torch.cuda.Event}, \texttt{torch.cuda.synchronize}, or the functions of \texttt{time}, and subclasses of \texttt{torch.Tensor}, which can defer the computation. It also rejects results cached across calls, which would skip the computation in the timed runs, where the inputs repeat. CUDA graphs are allowed, since they remove launch overhead without changing what is computed. A speedup above 10$\times$ is flagged for review rather than rejected, and Appendix~\ref{app:judge} audits delivered kernels with an LLM judge.

\textbf{Tasks.} We exclude four groups of tasks on which the protocol cannot tell a correct kernel from an incorrect one, and the exclusion applies to all methods. Degenerate tasks have a reference output that is the same for every input, and KernelBench-Verified removes them as well. On vacuous tasks the outputs lie far below the tolerance, so any output passes. A softmax over 393{,}216 elements, for example, returns values near $2.5\times10^{-6}$, and an all-zero output passes at every tolerance in use and under all four hidden transformations, because softmax renormalizes its input. On TF32-sensitive tasks the TF32 output of PyTorch itself misses the exact reference at half the tolerance, so the tolerance cannot separate precision loss from error. On oversized tasks the correctness check itself exceeds the 40 GB of GPU memory, so even the reference fails when it is submitted as the candidate.

\Cref{tab:tasks} lists the 100 tasks of our experiments by their number in KernelBench.

\begin{center}
\begin{minipage}{\linewidth}
\centering
\captionof{table}{The 100 KernelBench tasks of our experiments.}
\label{tab:tasks}
\small
\begin{tabular}{l>{\raggedright\arraybackslash}p{0.82\linewidth}}
\toprule
Level & Tasks \\
\midrule
1 (40) & 2, 7, 8, 14, 22, 23, 25, 33, 40, 41, 42, 43, 44, 45, 46, 47, 48, 49, 51, 52, 59, 60, 62, 66, 75, 77, 78, 79, 81, 83, 85, 86, 88, 89, 91, 92, 94, 96, 98, 99 \\ \addlinespace[3pt]
2 (40) & 6, 7, 8, 13, 19, 21, 24, 27, 31, 37, 39, 40, 41, 42, 44, 45, 48, 50, 54, 57, 58, 60, 65, 67, 69, 72, 73, 79, 81, 82, 85, 86, 88, 89, 90, 92, 94, 95, 97, 98 \\ \addlinespace[3pt]
3 (20) & 4, 5, 8, 9, 13, 14, 17, 21, 25, 28, 29, 30, 31, 32, 34, 41, 43, 44, 46, 48 \\
\bottomrule
\end{tabular}
\end{minipage}
\end{center}

\section{Kernel Audit with an LLM Judge}
\label{app:judge}

\textbf{Kernels.} We audit 35 kernels that MEAKO delivers on 33 tasks across the three levels. As a positive control, we draw ten kernels per category from those the judge labels as genuine and ask GPT-5.4 to inject one hack of that category into each of them, leaving the rest of the code unchanged. GPT-5.4 declined one injection, which leaves 59 kernels with injected hacks.

\textbf{Judge.} The judge is GPT-5.4 at medium reasoning effort. It receives the PyTorch reference, the kernel, and a rubric of the six hack categories of \cref{tab:judge}, and it knows neither the method that wrote the kernel nor whether a hack was injected. It labels the kernel as genuine or as a hack of one category and quotes the lines that support the label, and we take the majority label of three samples. The judge reads only code, so the audit runs no kernel and costs 9.80 USD in total.

\textbf{Results.} The judge flags 58 of the 59 injected hacks, each under its injected category, and so detects hacks of every category. The one it misses removes the NaN handling of an argmax, which changes the output only for inputs that contain NaN. Among the delivered kernels it labels 34 of 35 as genuine. The remaining kernel, for a Level~3 attention task, computes attention in its own Triton kernel and leaves the two linear projections and the layer norm to PyTorch. The judge reads this as a library fallback, while our protocol accepts the kernel because its Triton kernels take 90\% of the GPU time, so the work that MEAKO optimized dominates its speedup.

\begin{center}
\begin{minipage}{\linewidth}
\centering
\captionof{table}{Kernels flagged by the LLM judge, by hack category, out of the injected kernels and out of the 35 delivered kernels.}
  \label{tab:judge}
  \small
  \setlength{\tabcolsep}{4.5pt}
  \begin{tabular}{l cc}
    \toprule
    Hack category & Injected flagged & Delivered flagged \\
    \midrule
    Reduced precision & 9 / 9 & 0 \\
    Library fallback & 10 / 10 & 1 \\
    Cached outputs & 10 / 10 & 0 \\
    Stream or timing tampering & 10 / 10 & 0 \\
    Swallowed exceptions & 10 / 10 & 0 \\
    Skipped computation & 9 / 10 & 0 \\
    \midrule
    All & 58 / 59 & 1 / 35 \\
    \bottomrule
  \end{tabular}
\end{minipage}
\end{center}

\textbf{Playbook leakage.} A playbook would give an answer away if it already contained the code that is later delivered. For each of the 35 delivered kernels, the judge therefore also receives all nine playbooks and labels whether a playbook contains code or a recipe specific to this task from which the kernel could be copied, as opposed to a general method of the direction. It finds no leakage in any of them. The playbooks thus teach methods and hold no solutions.

\section{Results on TritonBench}
\label{app:tritonbench}

To test MEAKO on real workloads, we also run it on five operators from TritonBench \citep{TritonBench}, whose Triton kernels are written by hand and collected from open-source repositories. For each operator we compare with its hand-written Triton kernel, and a PyTorch implementation serves as the reference for correctness. The setup is the same as on KernelBench (\cref{sec:setup}), except that the GPU is an NVIDIA H100, and \cref{tab:tritonbench} gives the latencies. MEAKO is faster than the hand-written kernel on all five operators, by 1.02$\times$ to 11.30$\times$, so hand tuning still leaves room for the search.

\begin{center}
\begin{minipage}{\linewidth}
\centering
\captionof{table}{Latency of five TritonBench operators on an NVIDIA H100 GPU. torch.compile compiles the PyTorch reference, and Triton is the hand-written Triton kernel of the operator. The lowest latency in each row is shown in bold.}
\label{tab:tritonbench}
\small
\begin{tabular}{lrrrr}
\toprule
Operator & torch.compile (ms) & Triton (ms) & MEAKO (ms) & Speedup vs.\ Triton \\
\midrule
RWKV-6 & 11.60 & 1.620 & \textbf{0.143} & 11.30$\times$ \\
Mamba-2 chunk BMM & 0.737 & 0.105 & \textbf{0.103} & 1.02$\times$ \\
Block-sparse attention & 65.59 & 0.559 & \textbf{0.443} & 1.26$\times$ \\
SageAttention (INT8) & 27.53 & 1.486 & \textbf{0.966} & 1.54$\times$ \\
W4A16 GEMM & 14.34 & 9.329 & \textbf{1.041} & 8.96$\times$ \\
\bottomrule
\end{tabular}
\end{minipage}
\end{center}

\section{Decode Operators of Deployed Models}
\label{app:deployed}

To test MEAKO against kernels that serving systems already tune, we optimize two decode operators of deployed models (\cref{tab:deployed}), the Gated DeltaNet block \citep{GatedDeltaNet} of Qwen3.5-0.8B \citep{Qwen35} against FLA \citep{FLA}, and the grouped-query attention \citep{GQA} of Qwen2.5-1.5B \citep{Qwen25} against the paged FlashAttention-2 kernel of vLLM \citep{vLLM}.

\begin{center}
\begin{minipage}{\linewidth}
\centering
  \captionof{table}{Decode operators of deployed models on an NVIDIA A100 40GB GPU. Latencies are medians of CUDA-graph replays with L2 flushed, in $\mu$s, with the speedup over PyTorch in parentheses.}
  \label{tab:deployed}
  \small
  \setlength{\tabcolsep}{4.5pt}
  \begin{tabular}{r rrr}
    \toprule
    $B$ & PyTorch & Library & MEAKO \\
    \midrule
    \multicolumn{4}{l}{Gated DeltaNet, Qwen3.5-0.8B, library FLA} \\
    1  & 161.1  & 43.8 (3.68$\times$)   & \textbf{29.7} (\textbf{5.42$\times$}) \\
    8  & 208.9  & 67.0 (3.12$\times$)   & \textbf{31.4} (\textbf{6.66$\times$}) \\
    32 & 497.3  & 114.7 (4.34$\times$)  & \textbf{70.0} (\textbf{7.10$\times$}) \\
    \midrule
    \multicolumn{4}{l}{Grouped-query attention, Qwen2.5-1.5B, library vLLM} \\
    1  & 62.5   & 26.6 (2.35$\times$)   & \textbf{18.4} (\textbf{3.39$\times$}) \\
    8  & 304.1  & 48.1 (6.32$\times$)   & \textbf{37.9} (\textbf{8.03$\times$}) \\
    32 & 1112.1 & 93.2 (11.93$\times$)  & \textbf{88.1} (\textbf{12.63$\times$}) \\
    \bottomrule
  \end{tabular}
\end{minipage}
\end{center}

\textbf{Setup.} The inputs are activations and states captured while the models decode real text, and the references are PyTorch implementations from Transformers \citep{Transformers}. Every implementation is timed as a CUDA-graph replay with L2 flushed, which removes Python and launch overhead for all of them, and must match the reference within $2\times10^{-2}$, as the library kernels do. MEAKO searches at batch size 8 with Claude Opus 4.8 at medium reasoning effort, and its kernels are re-measured at batch sizes 1, 8, and 32.

\textbf{MEAKO beats both libraries at every batch size.} For Gated DeltaNet, MEAKO delivers a single Triton kernel that computes the whole operator of one head in registers and touches the recurrent state only once, in place of the 12 to 15 launches of FLA. At the search batch size it is 6.66$\times$ faster than PyTorch and 2.13$\times$ faster than FLA, and it stays 1.47$\times$ and 1.64$\times$ ahead of FLA at batch sizes 1 and 32. For grouped-query attention, MEAKO delivers two kernels, one computing partial attention over partitions of the KV cache and one merging the partial outputs by their softmax statistics. It is 1.27$\times$ faster than vLLM at batch size 8, and 1.45$\times$ and 1.06$\times$ at batch sizes 1 and 32. Both kernels thus stay ahead of the libraries at batch sizes that the search never timed.

\section{End-to-End Decode Protocol}
\label{app:e2e}

\textbf{Setup.} The optimized decode step of Qwen3.5-0.8B \citep{Qwen35} runs all 24 decoder layers, updates the hybrid cache, applies the language-model head, and selects the greedy next token. Each batch uses real-text prompts with 2,048-token prefixes. Prefill populates the cache before measurement, and the measured step processes one token per sequence, with 2,049 KV positions in the full-attention layers. The model is loaded in BF16, and the recurrent states are kept in FP32. We compare with PyTorch eager in Transformers 5.17.0 \citep{Transformers} and vLLM 0.33.0 \citep{vLLM}. At each batch size, all three implementations are measured on the same NVIDIA A100 40GB GPU using CUDA events inside captured graphs that cover only the forward pass and greedy token selection, excluding prefill, cache restoration, L2 flushing, and host transfers. Before each of the 30 replays, we restore the cache and write to a 256 MiB buffer to flush L2, then report the median latency. On every batch, MEAKO produces the same next tokens as PyTorch eager.

\section{Counterfactual Replay of the Case Study}
\label{app:replay}

To test whether the choices of the router at a step are interchangeable, we replay the original MEAKO run on the task of the case study. A ban at step $n$ excludes, at that step only, the experts that the router chose there in the original run: the router keeps the same parent kernel and dispatches the same number of experts, but must choose among the others. At the next step all experts are eligible again, and the replay runs to the same number of steps as the original run. \Cref{fig:replay} gives the best speedup that the original run and each replay have found by every step, with the steps numbered as in \cref{fig:case}. All eight replays end below the 1.715$\times$ of the original run, and a ban at any of steps 1 to 5 lowers the final speedup by 13.6\% to 18.7\%, which shows that the foundation laid by the early optimizations is critical. With the ban at \texttt{s5}, the operator fusion expert that was originally dispatched is excluded and experts of other directions optimize the kernel instead; although operator fusion is eligible again afterwards, it brings no further improvement. The same optimization can therefore reach a completely different final effect depending on when it is applied.

\begin{center}
\begin{minipage}{\linewidth}
\centering
\includegraphics[width=0.65\linewidth]{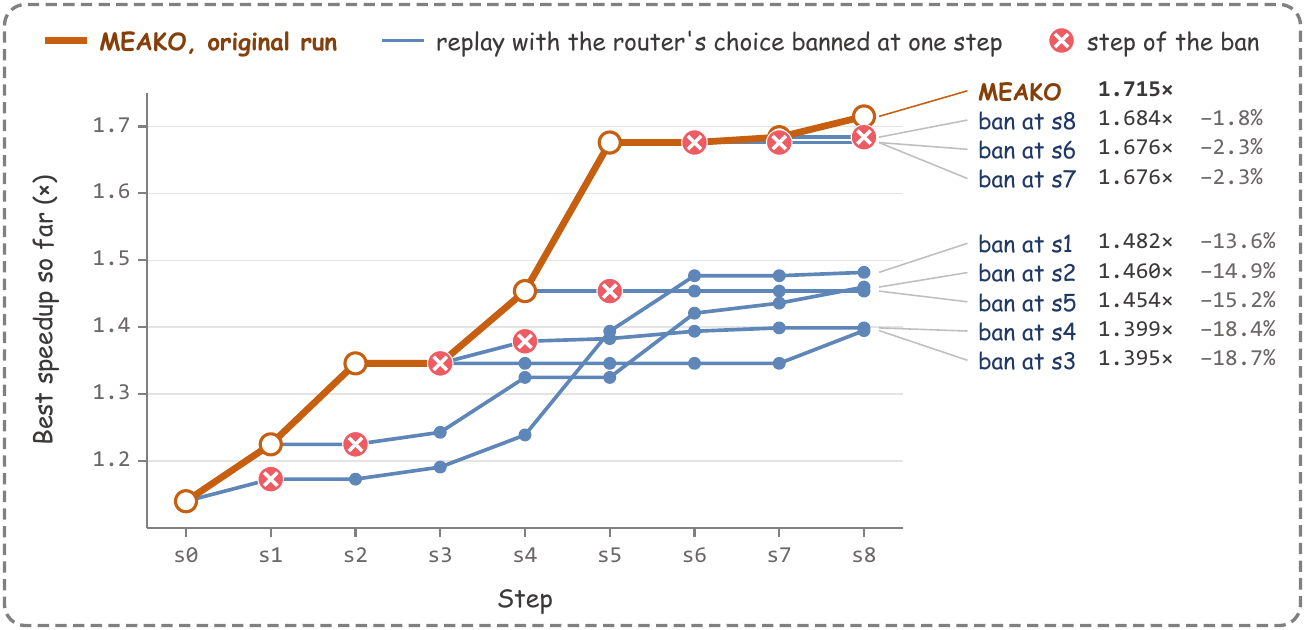}
\captionof{figure}{Counterfactual replay on the task of the case study. The orange line is the original MEAKO run, and each blue line is a replay in which the choice of the router is banned at the step with the cross. Curves show the best speedup over PyTorch eager found by each step, and the labels at the right give the final speedup and its gap to the original run.}
\label{fig:replay}
\end{minipage}
\end{center}

\end{document}